\documentclass[11pt,a4paper]{article}

\usepackage[hmargin=2.5cm,vmargin=2.5cm]{geometry}
\usepackage{microtype}
\usepackage{mathtools,amssymb,amsthm}
\usepackage{thmtools}
\usepackage{enumitem}
\usepackage{graphicx,tikz,nicematrix}
\usepackage[numbers,sort&compress]{natbib}
\usepackage{xurl}
\usepackage[hidelinks]{hyperref}
\usepackage{zref-clever}
\usepackage{titling}
\graphicspath{{figures/}}

\mathtoolsset{showonlyrefs}
\zcsetup{noname}
\setlist[enumerate]{label=(\roman*),ref=\roman*,align=left,
labelindent=0pt,labelwidth=2em,leftmargin=!}

\makeatletter
\@ifundefined{newcounteralias}{}{%
  \renewcommand{\thmt@autorefsetup}{%
    \@xa\def\csname\thmt@envname autorefname\@xa\endcsname\@xa{\thmt@thmname}}%
}
\makeatother

\newcommand{\pa}{\text{pa}}
\newcommand{\Gtri}{G_{\triangle}}
\newcommand{\dsep}{\mathrel{\perp_G}}
\newcommand{\indep}{\perp\!\!\!\perp}
\DeclareMathOperator{\supp}{supp}

\hypersetup{
    colorlinks=true,
    linkcolor=blue,
    citecolor=black,
    urlcolor=black
}

\usepackage[font=small,labelfont=bf]{caption}

\newtheorem{theorem}{Theorem}

\theoremstyle{definition}
\newtheorem{definition}[theorem]{Definition}
\newtheorem{proposition}[theorem]{Proposition}

\renewcommand{\paragraph}[1]{\par\noindent\textbf{#1.}\hspace{0.4em}}

\newcommand{\keywords}[1]{\par\noindent\textbf{Keywords.} #1\par}

\title{Nonparametric faithfulness violations due to cancellations of directed paths}

\author{%
  Silvan Vollmer$^{1,}$\thanks{Corresponding author.} \quad
  Bruna Bazaluk$^{2}$ \quad
  Alex Markham$^{1,3}$ \quad
  Alexander G.\ Reisach$^{4}$\\[0.4em]
  Luigi Gresele$^{1,5,}$\thanks{These authors contributed equally.} \quad
 Sebastian Weichwald$^{1,\dagger}$%
}

\date{\normalsize\today}

\begin{document}

\begingroup
\hypersetup{linkcolor=black}
\maketitle
\endgroup

\footnotetext[1]{Department of Mathematical Sciences, University of
Copenhagen, Copenhagen, Denmark.}

\footnotetext[2]{Department of Software Technology, Delft University of
Technology, Delft, Netherlands. Most of this work was done while BB
was at the Institute of Mathematics, Statistics and Computer Science,
University of São Paulo, São Paulo, Brazil.}

\footnotetext[3]{Pioneer Centre for SMARTbiomed.}

\footnotetext[4]{Prior Labs. Most of this work was done while AGR
was at CNRS, MAP5, Université Paris Cité, F-75006 Paris, France.}

\footnotetext[5]{Technical University of Denmark (DTU) from January~2027.}

\begin{abstract}
\noindent
Faithfulness is a common assumption in causal discovery and is violated when there are conditional independences not implied by the graph. We study when a cancellation of a directed path from a source variable to a target variable occurs and violates faithfulness. We formalise cancellations of a directed path in nonparametric structural causal models and focus on pointwise cancellations, where varying the value of the noise at the source variable leaves the target variable unchanged. A pointwise cancellation leads to conditional independence between the source variable and target variable given the source's parent variable. We show that several examples in the literature are pointwise cancellations of directed paths and characterise them through zeros in the Jacobian of the function that maps the noises to the variables. Finally, we propose a general construction for pointwise cancellations of directed paths in structural causal models consisting of three variables.
\end{abstract}

{\small\keywords{path cancellation, faithfulness violation, pointwise cancellation, Darmois construction.}}

\section{Introduction}\label{sec:intro}

To understand how variables relate to one another, we can learn a graph that represents which variables influence others, a task known as causal discovery. Some approaches for causal discovery use conditional independence tests \citep{Spirtes2000,Verma1991}. These approaches assume that whenever two variables are conditionally independent, the conditioning set separates them in the graph. This assumption, which is called \emph{faithfulness}, is violated if there are conditional independences not implied by the graph (see Definition~\zcref{def:faithfulness}). In this work, we study faithfulness violations that arise from a cancellation of a directed path in nonparametric structural causal models.

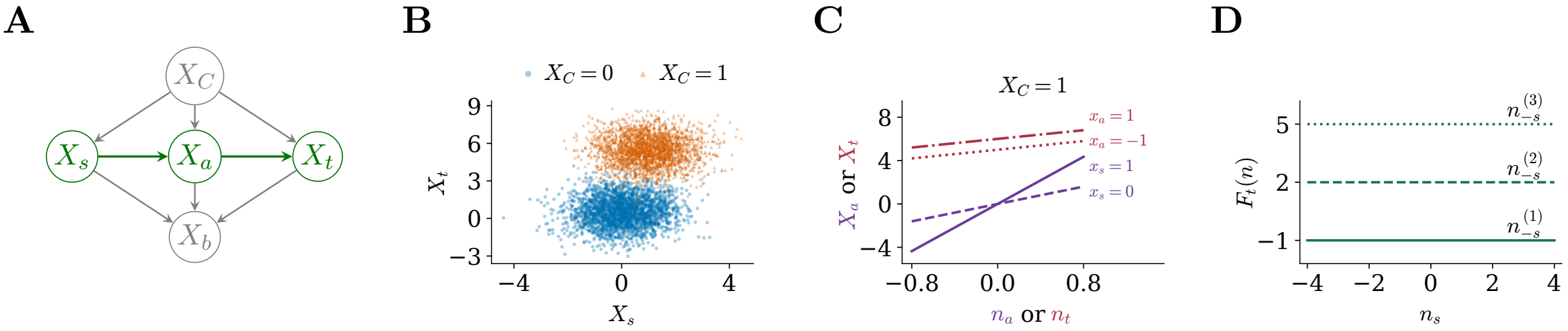
\begin{figure}[t]
    \centering
    \begin{minipage}{\linewidth} %
        \centering

        \begin{minipage}[t]{.24\linewidth}
            \vspace{0pt}
            \textbf{A}\par\smallskip
            \centering
            \resizebox{.78\linewidth}{!}{%
                \begin{tikzpicture}[
                    v/.style={circle, draw=gray, text=gray,
                              minimum size=6mm, inner sep=1pt},
                    p/.style={v, draw=green!45!black, text=green!45!black},
                    side/.style={->, >=stealth, gray, semithick},
                    patharrow/.style={->, >=stealth, green!45!black, thick}
                ]
                    \node[v] (c) at (0,1.05)  {$X_C$};
                    \node[p] (s) at (-1.6,0)  {$X_s$};
                    \node[p] (a) at (0,0)     {$X_a$};
                    \node[p] (t) at (1.6,0)   {$X_t$};
                    \node[v] (b) at (0,-1.05) {$X_b$};

                    \draw[side] (c) -- (s);
                    \draw[side] (c) -- (a);
                    \draw[side] (c) -- (t);
                    \draw[side] (s) -- (b);
                    \draw[side] (a) -- (b);
                    \draw[side] (t) -- (b);

                    \draw[patharrow] (s) -- (a);
                    \draw[patharrow] (a) -- (t);
                \end{tikzpicture}%
            }
        \end{minipage}\hfill
        \begin{minipage}[t]{.24\linewidth}
            \vspace{0pt}
            \textbf{B}\par\smallskip
            \centering
            \includegraphics[width=\linewidth, height=.75\linewidth,
                             keepaspectratio]{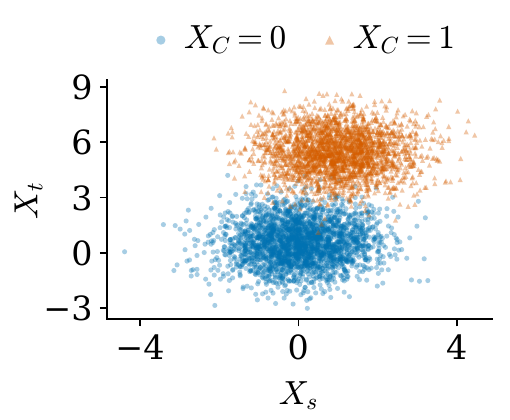}
        \end{minipage}
        \hfill
        \begin{minipage}[t]{.24\linewidth}
            \vspace{0pt}
            \textbf{C}\par\smallskip
            \centering
            \includegraphics[width=\linewidth, height=.75\linewidth,
                             keepaspectratio]{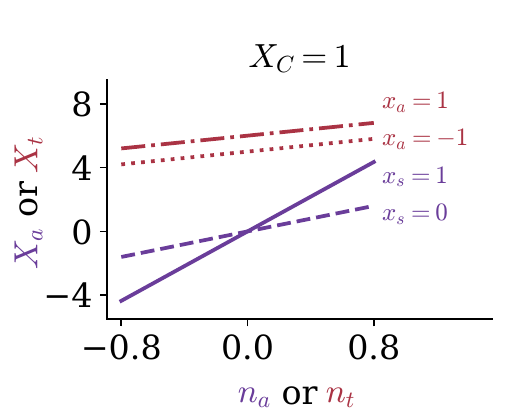}
        \end{minipage}\hfill
        \begin{minipage}[t]{.24\linewidth}
            \vspace{0pt}
            \textbf{D}\par\smallskip
            \centering
            \includegraphics[width=\linewidth, height=.75\linewidth,
                             keepaspectratio]{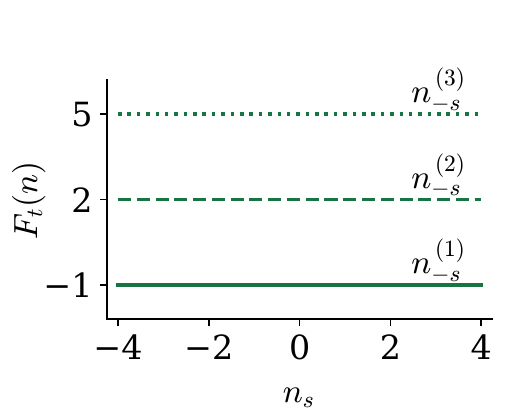}
        \end{minipage}

        \caption{Pointwise cancellation of the directed path
            $\textcolor{green!50!black}{X_s\to X_a\to X_t}$.
            \textbf{A} shows the graph with the directed path in green.
            \textbf{B} shows $X_t$ versus $X_s$, grouped by $X_C$. $X_t$ and $X_s$ are conditionally independent given $X_C$.
            \textbf{C} fixes $X_C=1$ and shows $X_a$ as a function of its noise realisation $n_a$ for two different values of the realisation $x_s$, and $X_t$ as a function of its noise $n_t$ for two different values of $x_a$. The mechanisms are structurally minimal (see Definition~\zcref{def:minimal}).
            \textbf{D} shows that the reduced form $F_t$ of $X_t$ is constant in $n_s$ for each
            of three fixed realizations of $n_{-s}$. We can detect a pointwise cancellation (see Definition~\zcref{def:pointwise_path_cancel}).}
        \label{fig:pointwise_cancellation}
    \end{minipage}
\end{figure}

\paragraph{Motivating example}
We illustrate a cancellation of a directed path in Figure~\zcref{fig:pointwise_cancellation} using a structural causal model, in which each variable $X_i$ is a function of its direct causes and a noise variable $N_i$ (see Definition~\zcref{def:scm}). The graph in Figure~\zcref{fig:pointwise_cancellation}-\textbf{A} contains a directed path from $X_s$ to $X_t$, which remains open given $X_C$. We simulate data from a model with the graph in Figure~\zcref{fig:pointwise_cancellation} where $X_C$ is binary, with details in Appendix~\zcref{app:figure1}. Figure~\zcref{fig:pointwise_cancellation}-\textbf{B} indicates that $X_t$ and $X_s$ are conditionally independent given $X_C$, which we formally show in Appendix~\zcref{app:figure1}. But in the graph \textbf{A} of Figure~\zcref{fig:pointwise_cancellation}, $X_s$ and $X_t$ are not separated by $X_C$. We call this a cancellation of a directed path (see Definition~\zcref{def:directed_path_cancel}). Faithfulness is violated because there is a conditional independence not implied by the graph.
In the model for Figure~\zcref{fig:pointwise_cancellation}, changing $X_s$ leads to a change in $X_a$ and changing $X_a$ leads to a change in $X_t$. We call this dependence structural minimality (see Definition~\zcref{def:minimal}), and we show it formally for the model of Figure~\zcref{fig:pointwise_cancellation} in Appendix~\zcref{app:figure1}. Figure~\zcref{fig:pointwise_cancellation}-\textbf{C} illustrates this dependence with $X_C$ being fixed at 1. Changing the realisation $x_s$ from 0 to 1 changes $X_a$ whenever the noise realisation $n_a\neq 0$, and changing $x_a$ from $-1$ to $1$ increases $X_t$ by one for all $n_t$. This leads to the following question: How can we detect a cancellation of a directed path? For this, we consider all variables as a function of their noises, which is called the reduced form \citep{Bollen1987}. Then, we can see that for all fixed noises other than the noise at $X_s$ (which is denoted by $n_{-s}$), $X_t$ in its reduced form $F_t$ is constant in the noise $n_s$. We call this a pointwise cancellation of a directed path (see Definition~\zcref{def:pointwise_path_cancel}) because the noise $n_s$ leaves $X_t$ unchanged for all other fixed noises. This is illustrated for three noise realisations in Figure~\zcref{fig:pointwise_cancellation}-\textbf{D} and a formal derivation of this function can be found in Appendix~\zcref{app:figure1}.

\paragraph{Contributions and outline}
In this work, we develop a formal framework for cancellations of a directed path in nonparametric structural causal models. Classical examples of cancellations of a directed path occur in linear models, where the contributions of two directed paths from $X_s$ to $X_t$ cancel \citep{McFatter1979,Uhler2013,Marx2021,pearl,jonas,Peters2014}. Alongside other cancellations of a directed path, we prove in Example~\zcref{ex:existing_faithfulness_violations} that these are pointwise cancellations of a directed path. We show that pointwise cancellations of a directed path correspond to zero entries of the Jacobian of the function
that maps the noises to the variables (see Theorem~\zcref{thm:total_path_zero_mixing} and \zcref{thm:faithfulness_jacobian_zero}).
We further relate pointwise cancellations of a directed path to independent component analysis. Drawing on this, we introduce a causal model for pointwise cancellations of a directed path with three variables, based on a construction by Georges Darmois \citep{Darmois1951} (see also
\citet{Hyvarinen1999}). We show that the Darmois construction is general in two respects. First, it can approximate any three continuous marginal distributions to arbitrary accuracy in total variation distance. Second, we identify a class of causal triangles with increasing mechanisms in which $X_1$ and $X_3$ are independent if and only if the triangle has a Darmois representation.

\paragraph{Related work}
In a linear Gaussian structural causal model, \citet[Section~4]{Uhler2013} show how paths in the graph determine the polynomial equations describing faithfulness violations. In this setting, intervention-adjacency faithfulness by \citet[Definition~3.1]{Mazaheri2025} implies our notion of structural minimality. For a fixed directed acyclic graph, faithfulness violations occur on a set of parameter values of Lebesgue measure zero in linear Gaussian Bayesian networks \citep{Spirtes2000} and discrete Bayesian networks \citep{Meek1995}. In the nonparametric setting, \citet[Theorem~5]{Boeken2026} show that unfaithful joint distributions form a nowhere dense subset of the Markov distributions in total variation.
For the causal triangle, Theorem~\zcref{thm:approximation_Darmois} shows that even within this set one can approximate any three continuous marginals simultaneously.
Our focus on how faithfulness violations arise connects our work to Jacobian-based causal discovery \citep[Table~5]{Reizinger2023}.
Whenever $X_s$ is an ancestor of $X_t$, the structural faithfulness assumption of \citet[Assumption~A.1]{Reizinger2023} requires $\partial F_t/\partial n_s$ to be nonzero almost surely.
Under the assumptions of Theorem~\zcref{thm:faithfulness_jacobian_zero}, a pointwise cancellation occurs if and only if this derivative vanishes everywhere.
In the setting of \citet[Assumption~2.1]{Cao2026}, terminal-response faithfulness is equivalent to the absence of pointwise cancellations.

\section{Preliminaries}\label{sec:prelim}

In this section, we introduce our notation, define conditions for a directed acyclic graph and a joint distribution and present our structural causal model.

\subsection{Notation}

A \emph{directed graph} $G \coloneqq (\mathcal V,\mathcal E)$ on the random variables $(X_i)_{i \in [p]}$, where $[p] \coloneqq \{1,\dots,p\}$ with $p \in \mathbb N$, consists of a vertex set $\mathcal V \coloneqq \{X_i\colon i \in [p]\}$ and
a directed edge set $\mathcal E\subseteq\mathcal V\times\mathcal V$. We use $X_i$ interchangeably for the random variable and the corresponding vertex in $G$. We exclusively consider \emph{directed acyclic graphs}, that is, directed graphs with no directed cycles. The \emph{parents} of $X_i$ are the vertices $X_k$ such that $X_k \to X_i$ is an edge in $G$. We denote their indices by
$\pa_i\coloneqq\{k\in[p]\colon (X_k,X_i)\in\mathcal E\}$ and the parent vector by $X_{\pa_i}$. A \emph{path} is a sequence of distinct vertices with an edge between each pair of consecutive vertices. A \emph{directed path} from the source variable $X_s$ to the target variable $X_t$ is a sequence of distinct vertices starting at $X_s$ and ending at $X_t$, with a directed edge pointing from each vertex to the next. The \emph{descendant} set of $X_i$ consists of all vertices reachable from $X_i$ by a directed path. The \emph{ancestor} set of $X_i$ consists of all vertices from which $X_i$ is reachable by a directed path. Two vertices are \emph{adjacent} if there is an edge between them and an internal vertex of a path is any vertex on the path that is not an endpoint. An internal vertex of a path is called a \emph{collider} if the two edges adjacent to it point towards it, and, otherwise, it is called a non-collider. For an index set $D\subseteq[p]$, we write $X_D\coloneqq(X_k)_{k\in D}$ and in graphical statements, $X_D$ denotes the set of vertices $\{X_k\colon k\in D\}$. For $S \subseteq [p]$, a path is \emph{blocked} by a set of vertices $X_S \subseteq \mathcal V$ if the path contains a non-collider that belongs to $X_S$ or if the path contains a collider and neither the collider nor any of its descendants belong to $X_S$. For pairwise disjoint index sets 
$A,B,S \subseteq [p]$, we say that $X_A$ and $X_B$ are \emph{$d$-separated} by $X_S$ in directed graph $G$, denoted by $X_A \dsep X_B \mid X_S$, if every path between $X_A$ and $X_B$ is blocked by $X_S$. 
Further terminology on graphs is given by \citet{pearl,Spirtes2000,jonas}.

For a random vector $X \coloneqq (X_i)_{i \in [p]}$, we denote the Borel state space of each random variable $X_i$ by $\mathcal X_i \subseteq \mathbb R$ and write $\mathcal X \coloneqq \prod_{i \in [p]} \mathcal X_i$ as well as $\mathcal X_{-i} \coloneqq \prod_{k\neq i}\mathcal X_k$. We regard vectors as column vectors and denote the support of the distribution of $X$ by $\supp (X)$. We use analogous notation for the noise variables $(N_i)_{i\in[p]}$. Fix a directed path from the source variable $X_s$ to the target variable $X_t$. We denote by $I_{s \to t}$ the set of all indices $k\in[p]$ such that $X_k$ lies on this directed path from $X_s$ to $X_t$, including the endpoint indices $s$ and $t$.

\subsection{Markov and faithfulness}

We introduce the Markov and faithfulness conditions for a directed acyclic graph $G$ and a joint probability distribution $P$ based on \citet[Section~6.5]{jonas}. The faithfulness assumption is that $G$ and $P$ satisfy the faithfulness condition. We begin with the (global) Markov condition.
\begin{definition}[Markov condition]
    Let $G$ be a directed acyclic graph with vertex set $\mathcal V$ and $P$ a probability distribution of $X$. The graph $G$ and the distribution $P$ satisfy the Markov condition if and only if for all pairwise disjoint index sets $A,B,S \subseteq [p]$ it holds that
    \begin{align}
    \label{eq:markov_cond_ind_set}
       X_A \dsep X_B \mid X_S \implies X_{A} \indep X_{B} \mid X_{S}.
    \end{align}
\end{definition}

Given the graph $G$, the Markov condition determines a set of conditional independences in $P$. If the probability distribution $P$ for a graph $G$ contains only the set of conditional independences entailed by the Markov condition, then they are faithful to one another.
\begin{definition}[Faithfulness]\label{def:faithfulness}
    Let $G$ be a directed acyclic graph with vertex set $\mathcal V$ and $P$ a probability distribution of $X$. The graph $G$ and the distribution $P$ satisfy the faithfulness condition if and only if for all pairwise disjoint index sets $A,B,S \subseteq [p]$ it holds that
    \begin{align}
    \label{eq:faithfulness_ind_set}
       X_{A} \indep X_{B} \mid X_{S} \implies X_A \dsep X_B \mid X_S.
    \end{align}
\end{definition}

\subsection{Structural causal model and structural minimality}

We consider a nonparametric structural causal model $M$ to represent causal relationships between variables. It can be associated with a graph $G^M$ by drawing a vertex for each endogenous variable $X_i$ in $M$ and an edge $X_k \rightarrow X_i$ for each $k \in \pa_i$ appearing on the right-hand side of $M$ to the variable $X_i$ on the left-hand side. We assume that the graph $G^M$ is acyclic and define a structural causal model as follows.
\begin{definition}[Structural causal model]
\label{def:scm}
    Let $p \in \mathbb N$ with $p \geq 2$. An acyclic structural causal model $M$ that induces a directed acyclic graph $G^M$ consists of a set of mutually independent, non-degenerate random variables $(N_i)_{i \in [p]}$ and measurable functions $(f_i)_{i \in [p]}$ such that
    \begin{align}
        X_i \coloneqq f_i \left( X_{\pa_i}, N_i \right), \quad i \in [p].
    \end{align}
    Moreover, it induces a unique, well-defined probability distribution on the variables $(X_i)_{i \in [p]}$ that we denote by $P^M$ (see \citet{Bongers2021}).
\end{definition}

Besides the observational distribution, a structural causal model also induces interventional and counterfactual distributions when changing the structural equations correspondingly (see \citet{Bongers2021}). We can write an acyclic structural causal model in a topological ordering \citep[Proposition~B.2]{jonas}, that is,
\begin{align}
\label{eq:scm_nonlinear}
    X_1 &\coloneqq f_1(N_1),\\
        X_i &\coloneqq f_i\left( X_{\pa_i},N_i\right),
        \qquad i=2,\ldots,p.
\end{align}
Writing $X\coloneqq(X_i)_{i \in [p]} \in \mathcal X$ and $N\coloneqq(N_i)_{i \in [p]} \in \mathcal N$, the model has a representation in its reduced form \citep{Bollen1987}
\begin{align}
    X=F(N)
\end{align}
where $F \coloneqq (F_i)_{i \in [p]}\colon \mathcal N \rightarrow \mathcal X$ is defined for all $n\coloneqq (n_i)_{i \in [p]} \in \mathcal N$ by
\begin{align}
    F_1(n) &\coloneqq f_1(n_1),\\
    F_i(n) &\coloneqq f_i \left(
         (F_k(n))_{k \in \pa_i},n_i
    \right),
    \qquad i=2,\ldots,p.
\end{align}

For an acyclic structural causal model $M$, we consider the Markov and the faithfulness conditions in the following proposition based on \citet{Bongers2021}.
\begin{proposition}[Conditions for a structural causal model]
\label{prop:scm_conditions}
    For an acyclic structural causal model $M$, let $G^M$ be the directed acyclic graph and $P^M$ its induced distribution.
    \begin{enumerate}
        \item\label{prop:scm_cond_1} The graph $G^M$ and the distribution $P^M$ satisfy the Markov condition by \citet[Theorem~6.3]{Bongers2021}.
        \item\label{prop:scm_cond_2} Fix $1 \leq s < t \leq p$ and a directed path from $X_s$ to $X_t$. If there exists an index set $C\subseteq[p]\setminus I_{s\to t}$ such that
        \begin{align}
            X_s \indep X_t \mid X_{C}
        \end{align}
        holds under $P^M$, then $G^M$ and $P^M$ violate the faithfulness condition.
    \end{enumerate}    
\end{proposition}
\begin{proof}[Proof of Proposition~\zcref{prop:scm_conditions}]
\leavevmode
     \begin{enumerate}
        \item\label{proof:scm_cond_1} We can apply \citet[Theorem~6.3-1]{Bongers2021} because the structural causal model $M$ is acyclic. The structural causal model $M$ is uniquely solvable by \citet[Proposition~3.4]{Bongers2021} and the Markov property holds by \citet[Theorem~6.3-1-(a)]{Bongers2021}.
        \item\label{proof:scm_cond_2} 
        By the construction of $C$, we have that $C\cap I_{s\to t}=\varnothing$. Thus, the path from $X_s$ to $X_t$ is not blocked by $C$, that is, 
        \begin{align}
            X_s \not \dsep X_t \mid X_C.
        \end{align}
        Since under $P^M$ we have that
        \begin{align}
            X_s \indep X_t \mid X_C,
        \end{align}
        $G^M$ and $P^M$ violate the faithfulness condition. 
    \end{enumerate}
\end{proof}
In Proposition~\zcref{prop:scm_conditions}-\zcref{prop:scm_cond_2}, we condition on $X_C$, where $C$ does not contain indices of variables on the chosen directed path from $X_s$ to $X_t$. When $C = \varnothing$, conditioning on $X_{C}$ means marginal independence. Next, we define a non-vacuity condition that excludes trivial faithfulness violations by drawing an arrow that is functionally dead, such as a parent multiplied by zero \citep[Remark~6.6]{jonas}. 

\begin{definition}[Structural minimality]\label{def:minimal}
For a variable $X_i \in \mathcal{X}_i$, we denote its parent vector by $X_{\pa_i} \in \mathcal{X}_{\pa_i}$ and the noise variable by $N_i \in \mathcal{N}_i$. The measurable function $f \colon \mathcal{X}_{\pa_i} \times \mathcal{N}_i \rightarrow \mathcal{X}_i$, called the mechanism of $X_i$, is structurally minimal if for all $k \in \pa_i$, there exist distinct $x_k,x_k' \in \supp(X_k)$ where $x_k \neq x_k'$ and $x_{\pa_i\setminus\{k\}}\in\supp(X_{\pa_i\setminus\{k\}})$ such that 
\begin{align}
    \Pr \big( f(x_k, x_{\pa_i\setminus\{k\}},N_i)\neq f(x_k', x_{\pa_i\setminus\{k\}},N_i) \big) >0.
\end{align}
\end{definition}
Here, the vector $(x_k, x_{\pa_i\setminus\{k\}})$ denotes the parent vector with $x_k$ in its indexed position. Structural minimality is different from causal minimality \citep[Section 3.4.2]{Spirtes2000}, which asks whether the Markov condition holds for subgraphs of $G$. Neither condition by itself implies faithfulness.

\section{Cancellation of a directed path}

\label{sec:cancellation_directed_path}
A cancellation of a directed path from its source variable $X_s$ to its target variable $X_t$ occurs if there is a directed path from $X_s$ to $X_t$, and $X_s$ and $X_t$ are conditionally independent given variables outside of this path.
\begin{definition}[Cancellation of a directed path]
\label{def:directed_path_cancel}
    Consider an acyclic structural causal model $M$ with structurally minimal causal mechanisms $(f_i)_{i \in [p]}$ in a topological ordering. Fix $1 \leq s < t \leq p$ and a directed path from $X_s$ to $X_t$. We say that a cancellation of a directed path from $X_s$ to $X_t$ occurs if there exists an index set $C\subseteq[p]\setminus I_{s\to t}$ such that
    \begin{align}
    \label{eq:cond_ind_pointwise_cancel}
        X_s \indep X_t \mid X_{C}
    \end{align}
    holds under $P^M$.
\end{definition}
By Proposition~\zcref{prop:scm_conditions}-\zcref{prop:scm_cond_2}, we have that a cancellation of a directed path violates faithfulness. In the remainder of this work, we focus on the particular case in which
\begin{align}
    C=\pa_s,
\end{align}
that is, the indices of the source's parent variable. By acyclicity, this is an admissible choice of $C$ because no parent of $X_s$ lies on a directed path from $X_s$ to $X_t$. 

\subsection{Pointwise cancellation of a directed path}

Now we introduce a pointwise cancellation of a directed path which holds pointwise for all noise realisations. 
\begin{definition}[Pointwise cancellation of a directed path]
\label{def:pointwise_path_cancel}
    Consider an acyclic structural causal model $M$ with structurally minimal causal mechanisms $(f_i)_{i \in [p]}$ in a topological ordering. Fix $1 \leq s < t \leq p$ and a directed path from $X_s$ to $X_t$. We say that a pointwise cancellation of a directed path from $X_s$ to $X_t$ occurs if for all fixed $n_{-s}\coloneqq(n_1,\ldots,n_{s-1},n_{s+1},\ldots,n_p) \in \mathcal N_{-s}$, the function 
    \begin{align}
        n_s \mapsto F_t(n_1,\ldots,n_{s-1},n_s,n_{s+1},\ldots,n_p)
    \end{align}
    is constant on $\mathcal N_s$.
\end{definition}
In other words, a pointwise cancellation of a directed path from $X_s$ to $X_t$ occurs if the noise $n_s$ at $X_s$ leaves $X_t$ unchanged for all other fixed noises. Throughout this work, we assume that varying the source noise $n_s$ can change the source variable $X_s$, that is, there exists $n_{-s}\in\mathcal N_{-s}$ such that the function $n_s \mapsto F_s(n)$ is nonconstant on $\mathcal N_s$. Otherwise, every directed path starting at $X_s$ would trivially satisfy Definition~\zcref{def:pointwise_path_cancel}.

The cancellation in Definition~\zcref{def:pointwise_path_cancel} is formulated purely in terms of the functional properties of the structural causal model rather than in terms of its induced distribution. In the following theorem, we show that a pointwise cancellation of a directed path implies the conditional independence in Equation~\zcref{eq:cond_ind_pointwise_cancel} for $C=\pa_s$.
\begin{theorem}[Implied independence by a pointwise cancellation of a directed path]
\label{thm:pointwise_path_cond_ind}
    Assume that there is a pointwise cancellation of a directed path from $X_s$ to $X_t$. Then, we have that 
    \begin{align}
        X_s \indep X_t \mid X_{\pa_s}.
    \end{align}
\end{theorem}
\begin{proof}[Proof of Theorem~\zcref{thm:pointwise_path_cond_ind}]
    Suppose there is a pointwise cancellation of a directed path from $X_s$ to $X_t$ and fix $a \in \mathcal N_s$. Under the assumptions of Definition~\zcref{def:pointwise_path_cancel}, we can write
    \begin{align}
    \label{eq:X_i_no_N_j_C}
        X_t = F_t(N_1,\dots,N_{s-1}, a, N_{s+1},\dots,N_p)
    \end{align}
    For $s=1$, we have that 
    \begin{align}
        X_t = F_t(a,N_2,\dots,N_p) \indep X_1
    \end{align}
    by the mutual independence of the noises. Now we consider fixed $2\leq s<t\leq p$ and we have that $X_{\pa_s}$ is a measurable function of $(N_1,\dots,N_{s-1})$ and $X_t$ is a measurable function of $(N_1,\dots,N_{s-1},N_{s+1},\dots,N_p)$ by Equation~\zcref{eq:X_i_no_N_j_C}. By the mutual independence of the noises, we have that $N_s \indep (X_t,X_{\pa_s})$ and thus 
    \begin{align}
    \label{eq:ind_nj_x_cond_cj}
        N_s \indep X_t \mid X_{\pa_s}.
    \end{align}
    From the structural causal model in Equation~\zcref{eq:scm_nonlinear}, we have that $X_s = f_s (X_{\pa_s},N_s)$. By the independence in Equation~\zcref{eq:ind_nj_x_cond_cj}, we have that 
    \begin{align}
        X_s \indep X_t \mid X_{\pa_s}.
    \end{align}
\end{proof}

A pointwise cancellation of a directed path  constitutes a faithfulness violation by Proposition~\zcref{prop:scm_conditions}-\zcref{prop:scm_cond_2}. The converse of Theorem~\zcref{thm:pointwise_path_cond_ind} does not hold in general because conditional independence can also arise through distributional cancellation after averaging over the noise variables, as we show in Section~\zcref{sec:dist-canc}.

\subsection{Examples of a pointwise cancellation of a directed path}

We revisit classical faithfulness violations and show that they arise from a pointwise cancellation of a directed path. All examples consider the following causal triangle.
\begin{definition}[Causal triangle]\label{def:triangle}
    Consider the random variables $(X_1,X_2,X_3) \in \mathcal X$ from an acyclic structural causal model $M$ that induces the directed acyclic graph $\Gtri$, both shown in Figure~\zcref{fig:scm_dag}.
    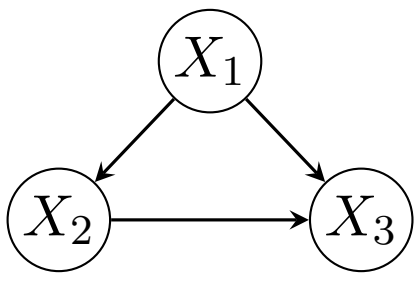
\begin{figure}[!htbp]
        \centering
        \begin{minipage}{0.48\linewidth}
            \[
            M\colon\left\{
            \begin{array}{rl}
            &X_1  \coloneqq N_1 \\
            &X_2  \coloneqq f_2\left(X_1, N_2\right) \\
            &X_3  \coloneqq f_3 \left(X_1, X_2, N_3\right)
            \end{array}
            \right.
            \]
        \end{minipage}
        \hfill
        \begin{minipage}{0.48\linewidth}
            \centering
            \begin{tikzpicture}[
                v/.style={circle, draw=black, text=black,
                          minimum size=6mm, inner sep=1pt},
                edgearrow/.style={->, >=stealth, black, semithick}
            ]
                \node at (-2.5,0.525) {$\Gtri\colon$};
            
                \node[v] (x1) at (0,1.05) {$X_1$};
                \node[v] (x2) at (-1,0) {$X_2$};
                \node[v] (x3) at (1,0)  {$X_3$};
            
                \draw[edgearrow] (x1) -- (x2);
                \draw[edgearrow] (x1) -- (x3);
                \draw[edgearrow] (x2) -- (x3);
            \end{tikzpicture}
        \end{minipage}
        \caption{Structural causal model $M$ and directed acyclic graph $\Gtri$ of a causal triangle.}
        \label{fig:scm_dag}
    \end{figure}
\end{definition}

For all examples, we show in Appendix~\zcref{app:proofs_directed_path} that the mechanisms are structurally minimal and that there is a pointwise cancellation of a directed path that leads to a faithfulness violation. Our examples include cancellation in linear models considered by \citet{McFatter1979,Uhler2013,Marx2021,pearl,jonas,Peters2014}, binary variables with exclusive or mechanisms discussed by \citet{Lee2020,Janzing2013}, and scale cancellations, such as channel inversion in wireless
communications \citep{Spencer2004}. 
\begin{restatable}[Classical faithfulness violations are pointwise cancellations of a directed path]{example}{examplespointwisecanc}
\label{ex:existing_faithfulness_violations}
\leavevmode\newline
    Let $X_1,X_2,X_3$ be random variables from a causal triangle. Hence, there is a directed path from $X_1$ to $X_3$.
    \begin{enumerate}
        \item\label{exam:faith_vio_lin}(linear model) Consider the linear functions 
        \begin{align}
            f_2\colon(X_1,N_2)  &\mapsto \alpha_{2,1}X_1 + N_2,\\
            f_3\colon(X_1,X_2,N_3)  &\mapsto \alpha_{3,1}X_1 + \alpha_{3,2}X_2 + N_3
        \end{align}
        where $N_1,N_2,N_3$ are mutually independent, non-degenerate random variables and $\alpha_{2,1},\alpha_{3,1}, \allowbreak \alpha_{3,2} \in \mathbb R \setminus \{0\}$. Further, assume that 
        \begin{align}
        \label{eq:path_canc_lin}
            \alpha_{3,1} + \alpha_{3,2} \alpha_{2,1} = 0.
        \end{align}
        \item\label{exam:faith_vio_bin}(binary exclusive or) Consider the functions 
        \begin{align}
            f_2\colon(X_1,N_2)  &\mapsto X_1 \oplus N_2,\\
            f_3\colon(X_1,X_2,N_3)  &\mapsto \left(X_1 \oplus X_2 \right) + N_3
        \end{align}
        where $\oplus$ is the exclusive or, that is $X \oplus Y = (X+Y) \mod 2$, and $N_1,N_2,N_3$ are mutually independent Bernoulli random variables with parameters $0 < p_i <1$ for $i \in \{1,2,3\}$.
        \item\label{exam:faith_vio_scale}(scale cancellation) Consider the functions
        \begin{align}
            f_2\colon(X_1,N_2)  &\mapsto a(X_1) N_2,\\
            f_3\colon(X_1,X_2,N_3)  &\mapsto \frac{X_2}{a(X_1)}  + N_3
        \end{align}
        where $a\colon \mathbb R \rightarrow \mathbb R \setminus \{0\}$ is a measurable function, which is nonconstant on the support of $X_1$, and $N_1,N_2,N_3$ are mutually independent, non-degenerate random variables.
    \end{enumerate}
    Then, for all examples \zcref{exam:faith_vio_lin,exam:faith_vio_bin,exam:faith_vio_scale}, the mechanisms $f_2,f_3$ are structurally minimal and for all $(n_2,n_3) \in \mathcal N_{-1}$ the function $n_1 \mapsto F_3(n)$ is constant. Therefore, there is a pointwise cancellation of a directed path from $X_1$ to $X_3$, and by Theorem~\zcref{thm:pointwise_path_cond_ind}, we have that $X_1 \indep X_3$, which constitutes a faithfulness violation by Proposition~\zcref{prop:scm_conditions}-\zcref{prop:scm_cond_2}.
\end{restatable}

\subsection{Linear models}

We consider pointwise cancellations of a directed path for linear structural causal models and relate them to linear independent component analysis. We can write Example~\zcref{ex:existing_faithfulness_violations}-\zcref{exam:faith_vio_lin} in analogy to \citet[Remark~6.5]{jonas} as
\begin{align}
X \coloneqq BX + N
\text{ with }
X=
\begin{pmatrix}
X_1\\
X_2\\
X_3
\end{pmatrix},
\quad
N=
\begin{pmatrix}
N_1\\
N_2\\
N_3
\end{pmatrix},
\quad
B =
\begin{pmatrix}
0 & 0 & 0\\
\alpha_{2,1} & 0 & 0\\
\alpha_{3,1} & \alpha_{3,2} & 0
\end{pmatrix}.
\end{align}
We have that $I-B$ is invertible and hence
\begin{align}
\label{eq:linear_ica_path}
    X = (I-B)^{-1} N 
    = \begin{pmatrix}
1 & 0 & 0\\
\alpha_{2,1} & 1 & 0\\
\textcolor{green!50!black}{\alpha_{3,1}+\alpha_{3,2}\alpha_{2,1}} & \alpha_{3,2} & 1
\end{pmatrix} N.
\end{align}

The linear structural causal models in Equation~\zcref{eq:linear_ica_path} are related to linear independent component analysis (see, for example, \citep{Hyvarinen2001}). In linear independent component analysis, $X$ represents a vector of observations, $(I-B)^{-1}$ the mixing matrix and $N$ a vector of independent sources. The mixing matrix is the function $F\colon \mathcal N \rightarrow \mathcal{X}$ defined above. A zero in the third row and first column of the mixing matrix, that is $\textcolor{green!50!black}{\alpha_{3,1}+\alpha_{3,2}\alpha_{2,1}} = 0$, leads for all $(n_2,n_3) \in \mathcal N_{-1}$ to a constant function $n_1 \mapsto F_3(n)$. A pointwise cancellation of a directed path in linear models corresponds to a zero in the mixing matrix. Further, the first subdiagonal of the mixing matrix is identical to the first subdiagonal of $B$ and consists of the direct effects of $X_1$ on $X_2$ and $X_2$ on $X_3$. To ensure structurally minimal mechanisms, we assume that they are non-zero. We extend this for general linear structural causal models in the following theorem, which is proven in Appendix~\zcref{app:proofs_directed_path}.

\begin{restatable}[A pointwise cancellation for linear models]{theorem}{thmlinearmodels}
\label{thm:total_path_zero_mixing}
Consider an acyclic structural causal model with linear causal mechanisms and non-zero edge coefficients, that is, in a topological ordering, we have for all $i \in [p]$ that
\begin{align}
     X_i \coloneqq \sum_{k \in \pa_i} \alpha_{i,k}X_k + N_i, \quad \alpha_{i,k}\neq 0 \text{ for all } k \in \pa_i. 
\end{align}
Fix $1 \leq s < t \leq p$ such that there is a directed path from $X_s$ to $X_t$. Then, conditional independence of $X_s$ and $X_t$ given $X_{\pa_s}$ is equivalent to the $(t,s)$-entry of the mixing matrix $A$ being zero, which is equivalent to a pointwise cancellation of the directed path from $X_s$ to $X_t$:
\begin{align}
\label{result:ind_iff_zero_mix_matix}
    X_s \indep X_t \mid X_{\pa_s} \iff A_{t,s} = 0 \iff & n_s \mapsto F_t(n) \text{ is constant for all fixed } n_{-s} \in \mathcal N_{-s}.
\end{align}
The mixing matrix is given by
\begin{align}
A=
\scalebox{0.75}{$\displaystyle
\begin{pNiceMatrix}[columns-width=8mm,cell-space-limits=8.5pt,margin]
1 & 0 & \cdots & \cdots & \cdots & 0 \\
\alpha_{2,1} & 1 & \ddots & \ddots & \ddots & \vdots \\
\textcolor{green!50!black}{A_{3,1}}
    & \alpha_{3,2} & \ddots & \ddots & \ddots & \vdots \\
\textcolor{green!50!black}{\vdots}
    & \textcolor{green!50!black}{\ddots}
    & \ddots & 1 & 0 & \vdots \\
\textcolor{green!50!black}{\vdots}
    & \textcolor{green!50!black}{\ddots}
    & \textcolor{green!50!black}{\ddots}
    & \alpha_{p-1,p-2} & 1 & 0 \\
\textcolor{green!50!black}{A_{p,1}}
    & \textcolor{green!50!black}{\cdots}
    & \textcolor{green!50!black}{\cdots}
    & \textcolor{green!50!black}{A_{p,p-2}}
    & \alpha_{p,p-1} & 1
\end{pNiceMatrix}$}.
\end{align}
and we have for all $1 \leq k < i \leq p$ that 
\begin{align}
\label{eq:A_ij_expression}
    A_{i,k} =  \underbrace{\alpha_{i,k}}_{\text{direct effect}} +  \underbrace{\sum_{l=k+1}^{i-1}\alpha_{i,l}A_{l,k}}_{\text{indirect effects}}.
\end{align}
\end{restatable}
In linear models, a pointwise cancellation of a directed path corresponds to a zero in the mixing matrix by Theorem~\zcref{thm:total_path_zero_mixing}. The equivalence in Equation~\zcref{result:ind_iff_zero_mix_matix} also holds if there is no directed path from $X_s$ to $X_t$. Interestingly, a pointwise cancellation is sufficient and necessary for conditional independence in linear models. Changing the noise $N_s$ from $n_s$ to $n_s'$ shifts $X_t$ by $A_{t,s} (n_s'-n_s)$ for all other fixed noises. Since no probability distribution on $\mathbb R$ is invariant under a non-zero translation, the conditional independence in Equation~\zcref{result:ind_iff_zero_mix_matix} holds if and only if $A_{t,s}=0$.

The entries in the first subdiagonal of $A$ are direct effects which are assumed to be non-zero for the causal parents to ensure structural minimality. Below the first subdiagonal of $A$, there are \textcolor{green!50!black}{$\frac{p^2-3p+2}{2}$} entries, each of which may vanish and lead to a conditional independence. A single directed path from $X_s$ to $X_t$ contributes a non-zero product of edge coefficients that cannot vanish by itself under structural minimality. Therefore, at least two directed paths from $X_s$ to $X_t$ are necessary for a pointwise cancellation of a directed path in linear models. 

Conditional independences appear for example when the direct effect equals the negative of the indirect effects. For the linear model in Example~\zcref{ex:existing_faithfulness_violations}-\zcref{exam:faith_vio_lin}, we have by Theorem~\zcref{thm:total_path_zero_mixing} that
\begin{align}
    X_1 \indep X_3 \iff \textcolor{green!50!black}{\alpha_{3,1}+\alpha_{3,2}\alpha_{2,1}} = 0.
\end{align}

\subsection{Differentiable causal mechanisms}

We now consider pointwise cancellations of a directed path for nonparametric structural causal models with differentiable causal mechanisms. The linear models in Theorem~\zcref{thm:total_path_zero_mixing} are a special case of this. In the terminology of nonlinear independent component analysis \citep{Hyvarinen1999}, the noise variables $N_i$ play the role of the independent components and $F$ that of the mixing function.
\begin{restatable}[A pointwise cancellation for differentiable mechanisms]{theorem}{thmdiffmodels}
\label{thm:faithfulness_jacobian_zero}
Assume we have an acyclic structural causal model where each $\mathcal N_i$ is a nonempty open interval. For all $i \in [p]$, $f_i$ is a structurally minimal and differentiable function, and the structural causal model in topological ordering \citep[Proposition~B.2]{jonas} is given by
\begin{align}
    X=F(N)
\end{align}
where $F= (F_i)_{i \in [p]}\colon \mathcal N \rightarrow \mathcal X$. Fix $1 \leq s < t \leq p$ such that there is a directed path from $X_s$ to $X_t$. Then, conditional independence of $X_s$ and $X_t$ given $X_{\pa_s}$ is implied by the $(t,s)$-entry of the Jacobian $J_F$ of $F$ being zero, which is equivalent to a pointwise cancellation of the directed path from $X_s$ to $X_t$:
\begin{align}
\label{eq:jacobian_zero_implies_ci}
 & X_s\indep X_t\mid X_{\pa_s} \\
    & \impliedby  [J_F(n)]_{t,s}  = 0 \text{ for all } n \in \mathcal N \\
    & \iff 
      n_s \mapsto F_t(n)  \text{ is constant } \text{for all fixed } n_{-s} \in \mathcal N_{-s}.
\end{align}
The Jacobian of $F$ is given for all $n \in \mathcal N$ by
\begin{align}
    J_F (n)
    &\coloneqq
    \left(
        \frac{\partial F_i}{\partial n_k} (n)
    \right)_{i,k \in [p]} 
    =
    \scalebox{0.75}{$\displaystyle
    \begin{pNiceMatrix}[columns-width=8mm,cell-space-limits=8.5pt,margin]
\partial_{n_1} f_1 & 0 & \cdots & \cdots & \cdots & 0\\
\partial_{n_1} F_2
    & \partial_{n_2} f_2
    & \ddots & \ddots & \ddots & \vdots\\
\textcolor{green!50!black}{\partial_{n_1} F_3}
    & \textcolor{green!50!black}{\partial_{n_2} F_3}
    & \ddots & \ddots & \ddots & \vdots\\
\textcolor{green!50!black}{\vdots}
    & \textcolor{green!50!black}{\ddots}
    & \textcolor{green!50!black}{\ddots}
    & \partial_{n_{p-2}} f_{p-2}
    & 0 & \vdots\\
\textcolor{green!50!black}{\vdots}
    & \textcolor{green!50!black}{\ddots}
    & \textcolor{green!50!black}{\ddots}
    & \textcolor{green!50!black}{\partial_{n_{p-2}} F_{p-1}}
    & \partial_{n_{p-1}} f_{p-1}
    & 0\\
\textcolor{green!50!black}{\partial_{n_1} F_p}
    & \textcolor{green!50!black}{\cdots}
    & \textcolor{green!50!black}{\cdots}
    & \textcolor{green!50!black}{\partial_{n_{p-2}} F_p}
    & \textcolor{green!50!black}{\partial_{n_{p-1}} F_{p}}
    & \partial_{n_{p}} f_{p}
\end{pNiceMatrix}$},
\end{align}
where $\partial_{n_k}$ denotes differentiation with respect
to $n_k$. For all $i \in [p]$, the derivative of $F_i$ is evaluated at $n$ and $\partial_{n_i}f_i$ at $\big((F_k(n))_{k\in\pa_i},n_i\big)$.
\end{restatable}
Theorem~\zcref{thm:faithfulness_jacobian_zero} considers pointwise cancellations of a directed path for nonparametric structural causal models with differentiable causal mechanisms and is proven in Appendix~\zcref{app:proofs_directed_path}. A pointwise cancellation of a directed path corresponds to a zero below the diagonal in the Jacobian of the mixing function. This statement in Equation~\zcref{eq:jacobian_zero_implies_ci} also holds if there is no directed path from $X_s$ to $X_t$.

Fix $1\leq s<p$, set $t \coloneqq s+1$ and assume there is an edge from $X_s$ to $X_{t}$ and fix all noises $n_{-s}$ except for $n_s$. In a linear model, changing $n_s$ by $\delta \neq 0$ changes $X_{t}$ by $\alpha_{t,s} \delta$ which is non-zero by structural minimality. In a nonlinear and differentiable model, $f_{t}$ can be constant over the values of $X_s$ attained by varying $n_s$. The position $(2,1)$ is special because a zero entry would contradict structural minimality of $f_2$ with respect to $X_1$. Compared to linear models, this results in $p-2$ additional positions on the first subdiagonal at which pointwise cancellations of a directed path can occur. 

\subsection{Purely distributional cancellations}
\label{sec:dist-canc}
The converse of Theorem~\zcref{thm:pointwise_path_cond_ind} does not hold in general for nonlinear models and we provide examples. That is, we can construct structural causal models with a conditional independence of the form in Theorem~\zcref{thm:pointwise_path_cond_ind} for a cancellation that is not a pointwise cancellation of a directed path. We call them purely distributional cancellations of a directed path since the cancellation happens after averaging over the noises. We provide the following examples and prove their distributional cancellation in Appendix~\zcref{app:proofs_directed_path}. Further examples of purely distributional cancellations with binary variables and exclusive or mechanisms are considered by \citet{Ramazi2026,Marx2021,Sadeghi2022}.

\begin{restatable}[Purely distributional cancellation of a directed path]{example}{exampledistribcanc}
\label{ex:distributional_cancellations}
    Let $(X_1,X_2,X_3) \in \mathcal X$ be variables from a causal triangle, and hence, for all $1\leq s<t\leq 3$, there is a directed path from $X_s$ to $X_t$.
    \begin{enumerate}
        \item (single edge sine) Consider 
        \begin{align}
            f_2\colon(X_1,N_2)  &\mapsto X_1 + N_2\\
            f_3\colon(X_1,X_2,N_3)  &\mapsto X_1 + \sin(X_2 + N_3)
        \end{align}
         where $N_1,N_2,N_3$ are mutually independent, $N_1,N_2 \sim \mathcal{N}(0,1)$, $N_3$ has a uniform distribution on $[0,2\pi]$. Then, we have that the mechanisms $f_2,f_3$ are structurally minimal and $X_2 \indep X_3 \mid X_1$ and for all fixed $(n_1,n_3) \in \mathbb R \times [0,2\pi]$, the function $n_2 \mapsto F_3(n) = n_1 + \sin(n_1 + n_2+n_3)$ is not constant. Faithfulness is violated by Proposition~\zcref{prop:scm_conditions}-\zcref{prop:scm_cond_2} but it is not a pointwise cancellation of a directed path.

         \item (random path) Consider 
         \begin{align}
            f_2\colon(X_1,N_2)  &\mapsto X_1 \oplus N_2\\
            f_3\colon(X_1,X_2,N_3)  &\mapsto (1-N_3)X_1 + N_3X_2
        \end{align}
        where $N_1,N_2,N_3$ are mutually independent Bernoulli random variables with probability $1/2,3/4,2/3$, respectively. Then, we have that the mechanisms $f_2,f_3$ are structurally minimal and $X_1 \indep X_3$ and for all fixed $(n_2,n_3) \in \{0,1\}^2$, the function $n_1 \mapsto F_3(n) = n_1 \oplus (n_2n_3)$ is not constant. Faithfulness is violated by Proposition~\zcref{prop:scm_conditions}-\zcref{prop:scm_cond_2} but it is not a pointwise cancellation of a directed path.
    \end{enumerate}
\end{restatable}

\section{A general construction for pointwise cancellations of a directed path}
\label{sec:darmois}

In the previous section, we defined pointwise cancellations of a directed path and provided examples. We now present a general construction for pointwise cancellations of a directed path in a causal triangle, which we call the Darmois triangle. Darmois triangles can approximate any continuous marginal distribution over three variables arbitrarily well and provide a complete characterisation of a pointwise cancellation of the directed path from $X_1$ to $X_3$.

\subsection{The Darmois triangle}

We define a new type of causal triangle based on a construction by Georges Darmois \citep{Darmois1951} (see also
\citet{Hyvarinen1999}).
\begin{definition}[Darmois triangle]
\label{def:darmois_triangle}
    Let $X_1,X_2,X_3$ be variables from a causal triangle. A Darmois triangle has the functions 
    \begin{align}
        f_2\colon(X_1,N_2)  &\mapsto g(X_1,\cdot)^{-1} (N_2)\\
        f_3\colon(X_1,X_2,N_3)  &\mapsto h(g(X_1,X_2)) + N_3
    \end{align}
     where $N_1,N_2,N_3$ are mutually independent, non-degenerate random variables and the following holds where we denote $S\coloneqq \supp(X_1)$.
     \begin{enumerate}
        \item\label{item:cond_darmois_n2} The variable $N_2$ follows a uniform distribution on the unit interval.
        \item\label{item:cond_darmois_g} The function $ g\colon S \times \mathbb R  \rightarrow (0,1)$ is jointly continuous and for all $x_1 \in S$, we have that
        \begin{align}
            g(x_1,\cdot)\colon \mathbb R \rightarrow (0,1)
        \end{align} 
        is a strictly increasing bijection. Further, there exist $x_1,x_1' \in S$ with $x_1 \neq x_1'$ and $x_2 \in \mathbb R$ such that $ g(x_1,x_2) \neq g(x_1',x_2)$.
        \item\label{item:cond_darmois_h} The function $h\colon (0,1) \rightarrow \mathbb R$ is continuous and strictly increasing.
     \end{enumerate}
\end{definition}

In a Darmois triangle, the function $g$ is a conditional cumulative distribution function, that is, we have for almost all $x_1 \in S$ and for all $x_2 \in \mathbb R$ that
\begin{align}
\label{eq:darmois_cond_cdf}
    \Pr (X_2 \leq x_2 \mid X_1 = x_1) &= \Pr (g(X_1,\cdot)^{-1} (N_2) \leq x_2 \mid X_1 = x_1) \\
    &= \Pr (g(x_1,\cdot)^{-1} (N_2) \leq x_2) \\
    &= \Pr (N_2 \leq g(x_1,x_2)) \\
    &= g(x_1,x_2).
\end{align}
Hence, the function $g(X_1,\cdot)^{-1}$ is the conditional quantile function of $X_2$ given $X_1$. The mechanisms of a Darmois triangle are structurally minimal, which we prove in Appendix~\zcref{app:proofs_darmois}, and the Darmois triangle exhibits a pointwise cancellation of a directed path and therefore violates faithfulness. 
\begin{restatable}[Structural minimality and faithfulness of the Darmois triangle]{proposition}{propdarmoisminfaith}
\label{prop:minimal_faithful_darmois}
Consider a Darmois triangle. Then, the following holds.
\begin{enumerate}
    \item\label{item:prop_darmois_minimal} The mechanisms $f_2$ and $f_3$ are structurally minimal.
    \item\label{item:prop_darmois_faithful} We have a pointwise cancellation of a directed path because for all $n_{-1} \in \mathcal{N}_{-1}$, we have that the function $n_1 \mapsto F_3(n)$ is constant. Thus, $X_1 \indep X_3$ and faithfulness is violated.
\end{enumerate}
\end{restatable}

\begin{proof}[Proof of Proposition~\zcref{prop:minimal_faithful_darmois}-\zcref{item:prop_darmois_faithful}]
    We show that the Darmois triangle exhibits a pointwise cancellation of a directed path. The Darmois triangle has a mixing function for all $n \in \mathcal N$ given by
    \begin{align}
        F(n)
        =
        \begin{pmatrix}
            n_1\\
            g(n_1,\cdot)^{-1}(n_2)\\
            h(n_2)+n_3
        \end{pmatrix}
    \end{align}
    where the third entry follows because 
    \begin{align}
    \label{eq:F_3_Darmois}
        h\left(g \left(n_1,g\left(n_1,\cdot\right)^{-1} \left(n_2\right) \right) \right) + n_3= h\left(g\left(n_1,\cdot \right) \left(g(n_1,\cdot)^{-1} \left(n_2 \right) \right) \right) + n_3 = h(n_2) + n_3.
    \end{align}
    For all $n_{-1} \in \mathcal{N}_{-1}$, we have that the function $n_1 \mapsto F_3(n)$ is constant. By Theorem~\zcref{thm:pointwise_path_cond_ind}, we have that $X_1 \indep X_3$, which is a faithfulness violation by Proposition~\zcref{prop:scm_conditions}-\zcref{prop:scm_cond_2}.
\end{proof}

\subsection{Generality of the Darmois triangle}

We study how expressive Darmois triangles are in their ability to represent marginal distributions. We show that any three continuous probability distributions on $\mathbb R$ can be approximated to arbitrary accuracy in total variation with a Darmois triangle.

\begin{restatable}[Marginal approximation with a Darmois triangle]{theorem}{thmdarmoisapprox}
\label{thm:approximation_Darmois}
    Let $\mu_1,\mu_2,\mu_3$ be probability distributions on $\mathbb R$ with continuous cumulative distribution functions. For all $\varepsilon >0$, there exists a Darmois triangle with random variables $X_1,X_2,X_3$ such that
    \begin{align}
        \mathbb P_{X_1} = \mu_1 \text{, } d_{\text{TV}} (\mathbb P_{X_2},\mu_2) < \varepsilon \text{ and } d_{\text{TV}} (\mathbb P_{X_3},\mu_3) < \varepsilon,
    \end{align}
    where for $i \in \{2,3\}$, $d_{\text{TV}}(\mathbb P_{X_i},\mu_i)\coloneqq\sup_{A\in\mathcal B(\mathbb R)}|\mathbb P_{X_i}(A)-\mu_i(A)|$ is the total variation distance between $\mu_{i}$ and $\mathbb P_{X_i}$, the distribution of $X_i$.
\end{restatable}

Theorem~\zcref{thm:approximation_Darmois} is proven in Appendix~\zcref{app:proofs_darmois} and shows that Darmois triangles can approximate any continuous marginal distribution arbitrarily well.
Now, we relate Darmois triangles to the class of increasing triangles, which are causal triangles with increasing causal mechanisms.

\begin{definition}[Increasing triangle]
    Let $X_1,X_2,X_3$ be variables from a causal triangle. An increasing triangle has the functions 
    \begin{align}
        f_2\colon (X_1,E) & \mapsto f(X_1,E) \\
        f_3\colon (X_1,X_2,N_3) & \mapsto m(X_1,X_2) + N_3
    \end{align}
    where $N_1,E,N_3$ are mutually independent, non-degenerate random variables and the following holds, where we write $S \coloneqq \supp (X_1)$.
    \begin{enumerate}
        \item\label{item:increasing_cdf} The cumulative distribution function of $E$, denoted by $F_E\colon \mathbb R \rightarrow (0,1)$, is a continuous and strictly increasing bijection.
        \item\label{item:increasing_f2} The function $f\colon S \times \mathbb R \rightarrow \mathbb R$ is jointly continuous and for all $x_1 \in S$, we have that 
        \begin{align}
            f(x_1,\cdot) \colon \mathbb R \rightarrow \mathbb R
        \end{align}
        is a strictly increasing bijection.
        Further, there exist $x_1,x_1' \in S$ with $x_1 \neq x_1'$ and $x_2 \in \mathbb R$ such that $f(x_1,x_2) \neq f(x_1',x_2)$.
        \item\label{item:increasing_f3} The function $m\colon S \times \mathbb R \rightarrow \mathbb R$ is jointly continuous and for all $x_1 \in S$, we have that 
        \begin{align}
            m(x_1, \cdot)\colon \mathbb R \rightarrow \mathbb R
        \end{align}
        is strictly increasing. 
        Further, there exist $x_1,x_1' \in S$ with $x_1 \neq x_1'$ and $x_2 \in \mathbb R$ such that $m(x_1,x_2) \neq m(x_1',x_2)$.
        \item\label{item:increasing_character_fct} The characteristic function of $N_3$ has no zeros.
    \end{enumerate}
\end{definition}

Increasing triangles encompass a flexible class of causal triangles with potentially nonlinear functions $f$ and $m$. Assumption~\zcref{item:increasing_cdf} is fulfilled by an atomless distribution of a random variable with support equal to $\mathbb R$ and Assumption~\zcref{item:increasing_f2} and \zcref{item:increasing_f3} ensure structural minimality of the causal mechanisms. Assumption~\zcref{item:increasing_character_fct} is satisfied by infinitely divisible distributions \citep[Lemma~7.5]{Sato1999} such as Gaussian, Cauchy, Laplace and all stable distributions \citep{Lukacs1970}. 

In the following theorem, we provide a complete characterisation of independence between $X_1$ and $X_3$ in increasing triangles. Theorem~\zcref{thm:uniqueness_darmois} is proven in Appendix~\zcref{app:proofs_darmois} and shows that an increasing triangle satisfies $X_1 \indep X_3$ if and only if it has a Darmois representation. All faithfulness violations via $X_1 \indep X_3$ in increasing triangles arise from cancellations of the directed path from $X_1$ to $X_3$.
\begin{restatable}[A complete characterisation of independence between $X_1$ and $X_3$ in increasing triangles]{theorem}{thmdarmoiscomplete}
\label{thm:uniqueness_darmois}
    Let $X_1,X_2,X_3$ be variables from an increasing triangle and we write $S \coloneqq \supp(X_1)$. The increasing triangle admits a representation that satisfies the conditions of a Darmois triangle, with the exception that the function $h$ in Definition~\zcref{def:darmois_triangle}-\zcref{item:cond_darmois_h} may vary with $x_1 \in S$. That is, we define for all $(x_1,u) \in S \times (0,1)$ the function $ h_{x_1}(u) \coloneqq m \left( x_1,f(x_1,F_E^{-1} (u)) \right)$. Then, 
    \begin{align}
        \label{eq:ind_iff_h}
        \boxed{
            X_1 \indep X_3 \iff \text{for all }x_1,x_1' \in S: \, h_{x_1} \equiv h_{x_1'},}
    \end{align}
    that is, $X_1 \indep X_3$ if and only if the increasing triangle admits a Darmois representation.
\end{restatable}

\section{Conclusion}

In this work, we study cancellations of a directed path that lead to faithfulness violations, which are conditional independences not implied by the graph. 
A directed path from the source variable $X_s$ to the target variable $X_t$ is cancelled if they are conditionally independent given variables that do not lie on this path. We focus on pointwise cancellations of a directed path from $X_s$ to $X_t$, where the noise $n_s$ leaves $X_t$ unchanged for all other fixed noises. In linear models, these cancellations correspond to zero entries in the mixing matrix. In differentiable models, the corresponding entries of the Jacobian of the mixing function vanish. Further, we present Darmois triangles as a general construction for pointwise cancellations of a directed path in a causal model consisting of three variables.

Faithfulness violations can also occur when two variables share common causes but neither is an ancestor of the other. For example, suppose that $X_1 \coloneqq N_1$, $X_2 \coloneqq N_2$, $X_3 \coloneqq X_1 + X_2 + N_3$ and $X_4 \coloneqq X_1 - X_2 + N_4$, where $N_1,N_2,N_3,N_4$ are independent standard Gaussian random variables. Since $\text{Cov}(X_3,X_4) = \text{Var}(N_1) - \text{Var}(N_2)=0$ and $X_3$ and $X_4$ are jointly Gaussian, we have that $X_3 \indep X_4$, which is a faithfulness violation. \citet[Supplement, Section~4]{Wu2020} make a similar observation in the context of nonlinear independent component analysis. An avenue for further research is therefore to characterise such cancellations in nonparametric models. For directed paths, one could also investigate cancellations for conditioning sets other than the parents of the source variable.

Pointwise cancellations of a directed path are related to changes in noise distributions, which is a form of soft intervention in causal inference \citep{Peters2016,Eberhardt2017}. If there is a pointwise cancellation of a directed path from $X_1$ to $X_3$, a soft intervention on $N_1$ like changing its distribution does not change the distribution of $X_3$.
This is specific to intervening on $N_1$ alone.
For example, in a Darmois triangle,
fixing the intermediate variable $X_2$ by a hard intervention
removes the edge $X_1\to X_2$ and thus also breaks the path $X_1\to X_2\to X_3$;
in this case, and for suitable intervention values $x_2$,
$X_3$ does depend on $X_1$ in the interventional distribution (in contrast to the observational distribution)
and a soft intervention on $N_1$,
on top of that on $X_2$,
does change the distribution of $X_3$
(in contrast to only intervening on $N_1$).
A cancelled path like $X_1\to X_3$
can thus leave a trace under joint interventions
but not under single-node interventions on the source variable $X_1$,
which mirrors the distinction between total and direct effects
\citep{Pearl2001,Eberhardt2013}. This motivates further research 
on how cancellations of directed paths
influence the effects of single-node and multi-node interventions.

\newpage
\par\bigskip
\begingroup
\setlength{\parindent}{0pt}
\setlength{\parskip}{0pt}

\textsf{\textbf{Use of large language models:}}
The authors used ChatGPT (OpenAI) to assist with the literature search, checking mathematical arguments, proofreading the manuscript and developing code for simulations. The authors reviewed, verified and corrected LLM content and retain full responsibility for the content of this manuscript.

\textsf{\textbf{Conflict of interest:}}
The authors declare that they have no conflict of interest.

\textsf{\textbf{Funding information:}}
SV and SW were supported by a research grant (0069071) from Novo Nordisk Fonden. This research was supported by the Pioneer Centre for AI, DNRF grant number P1. 
BB was partially supported by a QS Future17 SDG Challenge Award.
AM was supported by the Pioneer Centre for Statistical and Computational Methods for Advanced Research to Transform Biomedicine (SMARTbiomed), DNRF grant number P4.
LG was supported by the Danish Data Science Academy, which is funded by the Novo Nordisk Foundation (NNF21SA0069429). AGR received funding from the European Union’s Horizon 2020 research and innovation programme under the Marie Skłodowska-Curie grant agreement No 945332 and travel support under No 951847, as well as mobility funding from Université Paris Cité via the 2024 BDMI program.

\textsf{\textbf{Data availability statement:}}
The simulated data and the code used to generate Figure~\zcref{fig:pointwise_cancellation} are available from the corresponding author upon request.

\par
\endgroup

\appendix
\section*{\LARGE Appendix}
\section{Model for Figure~\texorpdfstring
  {\zcref{fig:pointwise_cancellation}}
  {\ref{fig:pointwise_cancellation}}}
\label{app:figure1}

We consider the following structural causal model. 
\begin{align}
    &X_C \coloneqq N_C \\
    &X_s \coloneqq X_C + N_s \\
    &X_a \coloneqq (1 + X_C) \exp(X_s) N_a \\
    &X_t \coloneqq 5X_C + 1_{X_a > 0} + N_t \\
    &X_b \coloneqq X_s + X_a + X_t + N_b \\
\end{align}
where $N_C$ is a Bernoulli random variable with $p=1/2$ and $N_s,N_a,N_t,N_b$ are standard Gaussian random variables. Assume that all five noise variables are mutually independent. First, we show that there is a pointwise cancellation of the directed path from $X_s$ to $X_t$. We have for all $n \in \mathcal N$ that
\begin{align}
    F_t(n) &= 5n_C + 1_{(1 + n_C) \exp(n_C + n_s) n_a > 0} + n_t \\
    &= 5n_C + 1_{n_a > 0} + n_t
\end{align}
because $\exp(n_C + n_s)> 0$ and $(1 + n_C) >0$. For all $n_{-s} \in \mathcal N_{-s}$, the function 
\begin{align}
\label{eq:F_t_function_example}
    n_s \mapsto F_t(n) = 5n_C + 1_{n_a > 0} + n_t
\end{align}
is constant, and hence, there is a pointwise cancellation of the directed path from $X_s$ to $X_t$ (see Definition~\zcref{def:pointwise_path_cancel}). By Theorem~\zcref{thm:pointwise_path_cond_ind}, we have that 
\begin{align}
    X_s \indep X_t \mid X_C.
\end{align}
Now we show that the functions $f_a \colon(X_C,X_s,N_a) \mapsto (1 + X_C) \exp(X_s) N_a$ and $f_t \colon(X_C,X_a,N_t) \mapsto 5X_C + 1_{X_a > 0} + N_t$ are structurally minimal according to Definition~\zcref{def:minimal} and we start with $f_a$. We choose distinct values $x_s, x_s' \in \mathbb R$, $x_s \neq x_s'$ such that for all $n_a \in \mathbb R \setminus \{0\}$  
\begin{align}
\label{eq:f_a_c_minim}
    f_a(1,x_s,n_a) - f_a(0,x_s,n_a) = \exp(x_s)n_a \neq 0.
\end{align}
Because Equation~\zcref{eq:f_a_c_minim} holds for all $n_a \in \mathbb R \setminus \{0\}$, we have that 
\begin{align}
    \Pr(f_a(1,x_s,N_a) \neq f_a(0,x_s,N_a)) = 1.
\end{align}
Further, we have for all $n_a \in \mathbb R \setminus \{0\}$ that
\begin{align}
\label{eq:f_a_s_minim}
    f_a(1,x_s,n_a) - f_a(1,x_s',n_a) = 2\left(\exp(x_s) - \exp(x_s')\right) n_a \neq 0
\end{align}
because $x_s \neq x_s'$ and the injectivity of the exponential function. Because Equation~\zcref{eq:f_a_s_minim} holds for all $n_a \in \mathbb R \setminus \{0\}$, we have that 
\begin{align}
    \Pr(f_a(1,x_s,N_a) \neq f_a(1,x_s',N_a)) = 1.
\end{align}
For $f_t$, we choose $x_a = 1$ and $x_a' = -1$ such that for all $n_t \in \mathbb R$  
\begin{align}
\label{eq:f_t_c_minim}
    f_t(1,x_a,n_t) - f_t(0,x_a,n_t) = 5 \neq 0.
\end{align}
Because Equation~\zcref{eq:f_t_c_minim} holds for all $n_t \in \mathbb R$, we have that 
\begin{align}
    \Pr(f_t(1,x_a,N_t) \neq f_t(0,x_a,N_t)) = 1.
\end{align}
Further, we have for all $n_t \in \mathbb R$ that
\begin{align}
\label{eq:f_t_a_minim}
    f_t(0,x_a,n_t) - f_t(0,x_a',n_t) = 1 \neq 0.
\end{align}
Because Equation~\zcref{eq:f_t_a_minim} holds for all $n_t \in \mathbb R$, we have that 
\begin{align}
    \Pr(f_t(0,x_a,N_t) \neq f_t(0,x_a',N_t)) = 1.
\end{align}
All chosen values lie in the required supports and we have shown that $f_a$ and $f_t$ are structurally minimal.

For Figure~\zcref{fig:pointwise_cancellation}-\textbf{B}, we simulate $5000$ observations from the structural causal model from above. In Figure~\zcref{fig:pointwise_cancellation}-\textbf{C}, we fix $X_C=1$ and draw the causal mechanisms for $X_a$ and $X_t$ as a function of their respective noises $n_a$ and $n_t$ for different values of $x_s$ and $x_a$, respectively. For Figure~\zcref{fig:pointwise_cancellation}-\textbf{D}, we consider three fixed realisations of $n_{-s}=(n_C,n_a,n_t,n_b)$ given by
\begin{align}
    n_{-s}^{(1)} &= (0,-0.50,-1,0), \\
    n_{-s}^{(2)} &= (0,0.75,1,0), \\
    n_{-s}^{(3)} &= (1,-0.25,0,0).
\end{align}
By Equation~\zcref{eq:F_t_function_example}, we have that the corresponding functions $n_s \mapsto F_t(n)$ are constant with values $-1$, $2$ and $5$, respectively.

\section{Proofs of Section~\texorpdfstring
  {\zcref{sec:cancellation_directed_path}}
  {\ref{sec:cancellation_directed_path}}}
\label{app:proofs_directed_path}

We restate the statements of Section~\zcref{sec:cancellation_directed_path} and prove them.

\examplespointwisecanc*
\begin{proof}[Proof of Example~\zcref{ex:existing_faithfulness_violations}]
\leavevmode
We show for all examples that $f_2,f_3$ are structurally minimal and for all $(n_2,n_3) \in \mathcal N_{-1}$ that $n_1 \mapsto F_3(n)$ is constant.
\begin{enumerate}
    \item 
    We first show the structural minimality of $f_2$. We choose two distinct values $x_1,x_1' \in \mathbb R$, $x_1 \neq x_1'$ in the support of $X_1$, which exist since $N_1$ is non-degenerate. Then, we have for all $n_2 \in \mathbb R$ that
     \begin{align}
     \label{eq:n_2_for_all}
        f_2(x_1,n_2) - f_2(x_1',n_2) = (\alpha_{2,1} x_1 + n_2) - (\alpha_{2,1} x_1' + n_2) = \alpha_{2,1} (x_1 - x_1') \neq 0
    \end{align}
    because $\alpha_{2,1} \neq 0$ and $x_1 \neq x_1'$. Since Equation~\zcref{eq:n_2_for_all} holds for all $n_2 \in \mathbb R$, we have that 
    \begin{align}
        \Pr \left( f_2(x_1,N_2) \neq f_2(x_1',N_2) \right) = 1.
    \end{align}
    For $f_3$, we additionally choose two distinct values $x_2,x_2' \in \mathbb R$, $x_2 \neq x_2'$ in the support of $X_2$, which exist since $N_1,N_2$ are independent and non-degenerate. Then, we have for all $n_3 \in \mathbb R$ that
     \begin{align}
     \label{eq:n_3_for_all}
        f_3(x_1,x_2,n_3) - f_3(x_1,x_2',n_3) &= (\alpha_{3,1} x_1 + \alpha_{3,2} x_2 + n_3) - (\alpha_{3,1} x_1 + \alpha_{3,2} x_2' + n_3) \\ &=  \alpha_{3,2} (x_2 - x_2') \neq 0
    \end{align}
    because $\alpha_{3,2}\neq 0$ and $x_2\neq x_2'$. Since Equation~\zcref{eq:n_3_for_all} holds for all $n_3 \in \mathbb R$, we have that 
    \begin{align}
        \Pr \left( f_3(x_1,x_2,N_3) \neq f_3(x_1,x_2',N_3) \right) = 1.
    \end{align}
    Further, we have for all $n_3 \in \mathbb R$ that
     \begin{align}
     \label{eq:n_3_for_all_2}
        f_3(x_1,x_2,n_3) - f_3(x_1',x_2,n_3) &= (\alpha_{3,1} x_1 + \alpha_{3,2} x_2 + n_3) - (\alpha_{3,1} x_1' + \alpha_{3,2} x_2 + n_3) \\ &=  \alpha_{3,1} (x_1 - x_1') \neq 0
    \end{align}
    because $\alpha_{3,1}\neq 0$ and $x_1\neq x_1'$. Since Equation~\zcref{eq:n_3_for_all_2} holds for all $n_3 \in \mathbb R$, we have that 
    \begin{align}
        \Pr \left( f_3(x_1,x_2,N_3) \neq f_3(x_1',x_2,N_3) \right) = 1
    \end{align}
    and $f_3$ is structurally minimal. To show the pointwise cancellation of a directed path, we consider for all $(n_1,n_2,n_3) \in \mathcal N$
    \begin{align}
        F_3(n_1,n_2,n_3) &= \alpha_{3,1}n_1 + \alpha_{3,2}(\alpha_{2,1}n_1 + n_2) + n_3 \\
        &= (\alpha_{3,1} + \alpha_{3,2}\alpha_{2,1})n_1 + \alpha_{3,2}n_2 + n_3
    \end{align}
    and since $\alpha_{3,1} + \alpha_{3,2}\alpha_{2,1} = 0$, we have
    \begin{align}
        F_3(n_1,n_2,n_3) = \alpha_{3,2}n_2 + n_3.
    \end{align}
    Thus, for all $(n_2,n_3) \in \mathcal N_{-1}$ , the function $n_1 \mapsto F_3(n)$ is constant.
    \item First, we show structural minimality for $f_2$. Following the definition of structural minimality, we have that
    \begin{align}
        & \Pr \left( f_2(0,N_2)  \neq f_2(1,N_2)  \right) = \Pr \left( 0 \oplus  N_2  \neq 1 \oplus  N_2 \right) =  \Pr \left( N_2  \neq 1 \oplus  N_2 \right) \\ &= \Pr \left( 1  \neq 1 \oplus  1 \mid N_2 = 1\right) \Pr \left( N_2=1\right) + \Pr \left( 0  \neq 1 \oplus  0 \mid N_2 = 0\right) \Pr \left( N_2=0\right) \\
        &= \Pr \left( N_2=1\right) + \Pr \left( N_2=0\right) = 1
    \end{align}
    by the law of total probability and hence $f_2$ is structurally minimal. For $f_3$, we have that
    \begin{align}
         \Pr \left( f_3(1,1,N_3)  \neq f_3(0,1,N_3)  \right) &= \Pr \left( (1 \oplus 1) +  N_3  \neq  (0 \oplus 1) +  N_3\right) \\
         &= \Pr \left(  N_3  \neq  1 +  N_3\right) \\
         &= 1
    \end{align}
    and
    \begin{align}
         \Pr \left( f_3(1,1,N_3)  \neq f_3(1,0,N_3)  \right) &= \Pr \left( (1 \oplus 1) +  N_3  \neq  (1 \oplus 0 )+  N_3\right) \\
         &= \Pr \left(  N_3  \neq  1 +  N_3\right) \\
         &= 1
    \end{align}
    and hence $f_3$ is structurally minimal. Next, we show that there is a pointwise cancellation of a directed path. We have for all $(n_1,n_2,n_3) \in \{0,1\}^3$ that
    \begin{align}
        F_3(n_1,n_2, n_3) &= \left(n_1 \oplus ( n_1 \oplus n_2) \right)+ n_3 \\
        &= \left( (n_1 \oplus  n_1) \oplus n_2 \right) + n_3 \\
        &=  n_2 + n_3
    \end{align}
    by the associativity of the exclusive or. Thus, for all $(n_2,n_3) \in \{0,1\}^2$, the function $n_1 \mapsto F_3(n)$ is constant.
    \item First, we consider the structural minimality of $f_2$. Since $a\colon \mathbb R \rightarrow \mathbb R \setminus \{0\}$ is nonconstant on the support of $X_1$ and $N_1$ is non-degenerate, there exist $x_1,x_1' \in \mathbb R$ and $x_1 \neq x_1'$ in the support of $X_1$, for which $a(x_1) \neq a(x_1')$. Then, we have for all $n_2 \in \mathbb R \setminus \{0\}$ that
     \begin{align}
     \label{eq:n_2_for_all_scale}
        f_2(x_1,n_2) - f_2(x_1',n_2) = a(x_1)n_2 -  a(x_1')n_2 = \left(a(x_1) -  a(x_1') \right)n_2\neq 0.
    \end{align}
    Since Equation~\zcref{eq:n_2_for_all_scale} holds for all $n_2 \in \mathbb R \setminus \{0\}$ and since $N_2$ is non-degenerate, we have that 
    \begin{align}
        \Pr \left( f_2(x_1,N_2) \neq f_2(x_1',N_2) \right) >0.
    \end{align}
    Further, we fix an $x_2 \in \mathbb R \setminus\{0\}$ in the support of $X_2$ such that for all $n_3 \in \mathbb R$ we have that
     \begin{align}
     \label{eq:n_3_for_all_scale}
        f_3(x_1,x_2,n_3) - f_3(x_1',x_2,n_3) &= \left( \frac{x_2}{a(x_1)} + n_3 \right) -  \left( \frac{x_2}{a(x_1')} + n_3 \right) \\
        &= x_2 \left( \frac{1}{a(x_1)} - \frac{1}{a(x_1')}\right) \\
        &\neq 0
    \end{align}
    because $a(x_1) \neq a(x_1')$ and $x_2 \neq 0$. Since Equation~\zcref{eq:n_3_for_all_scale} holds for all $n_3 \in \mathbb R$ and $N_3$ is non-degenerate, we have that 
    \begin{align}
        \Pr \left( f_3(x_1,x_2,N_3) \neq f_3(x_1',x_2,N_3) \right) =1.
    \end{align}
    Now we choose two distinct values $x_2,x_2' \in \mathbb R$, $x_2 \neq x_2'$ in the support of $X_2$, which exist since $a$ is nonconstant and $N_1,N_2$ are independent and non-degenerate. Thus, for a fixed $x_1 \in \mathbb R$ in the support of $X_1$, we have for all $n_3 \in \mathbb R$ that 
    \begin{align}
    \label{eq:n_3_for_all_scale_2}
        f_3(x_1,x_2,n_3) - f_3(x_1,x_2',n_3) &= \left( \frac{x_2}{a(x_1)} + n_3 \right) -  \left( \frac{x_2'}{a(x_1)} + n_3 \right) \\
        &= \frac{1}{a(x_1)} \left(  x_2 - x_2'\right) \neq 0
    \end{align}
    because $a(x_1) \neq 0$ and $x_2 \neq x_2'$. Since Equation~\zcref{eq:n_3_for_all_scale_2} holds for all $n_3 \in \mathbb R$ and $N_3$ is non-degenerate, we have that 
    \begin{align}
        \Pr \left( f_3(x_1,x_2,N_3) \neq f_3(x_1,x_2',N_3) \right) =1
    \end{align}
    and $f_3$ is structurally minimal. To show the pointwise cancellation of a directed path, we have for all $(n_1,n_2,n_3) \in \mathcal N$ that
    \begin{align}
        F_3(n_1,n_2,n_3) = n_2 + n_3
    \end{align}
    Thus, for all $(n_2,n_3) \in \mathcal N_{-1}$, the function $n_1 \mapsto F_3(n)$ is constant.
\end{enumerate}
\end{proof}

\thmlinearmodels*
\begin{proof}[Proof of Theorem~\zcref{thm:total_path_zero_mixing}]
\paragraph{We first derive the mixing matrix}
Let $B \coloneqq (\alpha_{i,k})_{i,k \in [p]}$ 
with zeros on and above the diagonal and hence, it is nilpotent. In matrix form, following \citet[Remark~6.5]{jonas}, we have that 
\begin{align}
    X \coloneqq BX + N
\end{align}
We have that $I-B$ is invertible and we obtain a unique solution \citep[Equation~6.2]{jonas} by
\begin{align}
\label{eq:solution_peters}
    X = (I-B)^{-1}N = AN, \qquad A\coloneqq (I-B)^{-1}
\end{align}
where $A$ is the mixing matrix of linear independent component analysis. Since the matrix $B$ is nilpotent, we have that $B^p = 0$ and 
\begin{align}
    (I-B) (I+\sum_{i=1}^{p-1}B^i) = I +\sum_{i=1}^{p-1}B^i - B - \sum_{i=2}^{p}B^i = I - B^p  =I
\end{align}
such that $A = I+\sum_{i=1}^{p-1}B^i$ and $(I-B)A = A-BA = I$. Adding $BA$ leads to
\begin{align}
    A = I + BA
\end{align}
and considering the $(i,k)$ entry of $A$, we have that
\begin{align}
    A_{i,k} = 1_{i=k} + \sum_{l \in [p]}\alpha_{i,l}A_{l,k}.
\end{align}
Because $I-B$ is lower triangular, we have that $A$ is lower triangular and thus for all $i<k$ we have that $A_{i,k}=0$. Further, we have for all $i \leq k$ that $\alpha_{i,k} = 0$ because $B$ is strictly lower triangular. Thus, for all $1 \leq k < i \leq p$, we have that
\begin{align}
    A_{i,k} =  \sum_{l=k}^{i-1}\alpha_{i,l}A_{l,k} = \alpha_{i,k}A_{k,k} + \sum_{l=k+1}^{i-1}\alpha_{i,l}A_{l,k}
\end{align}
where $\sum_{l=k+1}^{i-1}\alpha_{i,l}A_{l,k}$ is understood to be zero for $i = k+1$. Since $A_{k,k} = 1$, we have for $1 \leq k < i \leq p$ that 
\begin{align}
    A_{i,k} =  \alpha_{i,k} + \sum_{l=k+1}^{i-1}\alpha_{i,l}A_{l,k}.
\end{align}
We consider the $\frac{p^2-p}{2} - (p-1) = \frac{p^2-3p+2}{2}$ entries strictly below the first subdiagonal, which may vanish.

\paragraph{Now we show that a zero in the mixing matrix implies conditional independence}
Now we show that for $1 \leq s < t \leq p$, we have that 
\begin{align}
    A_{t,s} = 0 \implies  X_s \indep X_t \mid X_{\pa_s}.
\end{align}
We have that 
\begin{align}
\label{eq:reduced_form_proof}
    X = AN
\end{align}
by Equation~\zcref{eq:solution_peters} and we fix $1 \leq s < t \leq p$. We define
\begin{align}
    g(X_{\pa_s}) \coloneqq \sum_{k\in\pa_s}\alpha_{s,k}X_k, \quad
    R\coloneqq\sum_{\substack{1\leq k\leq t\\k\neq s}}A_{t,k}N_k.
\end{align}
The structural equation for $X_s$ and the lower triangular $A$ in the reduced form in Equation~\zcref{eq:reduced_form_proof} give 
\begin{align}
    X_s=g(X_{\pa_s}) + N_s, \quad X_t=A_{t,s}N_s+R.
\end{align}
Both $X_{\pa_s}$ and $R$ are measurable functions of $N_{-s}$ and by the mutual independence of the noises, we have that
\begin{align}
    N_s\indep(X_{\pa_s},R).
\end{align}
Suppose that $A_{t,s}=0$, we have that $X_t=R$ such that $N_s\indep(X_{\pa_s},X_t)$ and hence
\begin{align}
    N_s\indep X_t \mid X_{\pa_s}.
\end{align}
Since $X_s=g(X_{\pa_s})+N_s$, it follows that 
\begin{align}
    X_t\indep X_s\mid X_{\pa_s}.
\end{align}

\paragraph{Now we show that conditional independence implies a zero in the mixing matrix}
Now we show that for $1 \leq s < t \leq p$, we have that 
\begin{align}
    X_s \indep X_t \mid X_{\pa_s} \implies A_{t,s} = 0.
\end{align}
Suppose that $X_s\indep X_t\mid X_{\pa_s}$. Since
$N_s=X_s-g(X_{\pa_s})$, we have that 
\begin{align}
    N_s\indep X_t\mid X_{\pa_s}.
\end{align}
Together with $N_s\indep X_{\pa_s}$, this gives 
\begin{align}
    N_s\indep(X_t,X_{\pa_s}) \text{ and } N_s\indep X_t
\end{align}
by the contraction and decomposition condition, respectively (see \citet{Maathuis2019}). Since $R\indep N_s$ and $N_s\indep X_t$, we have for almost all $n_s \in \mathcal N_s$ that
\begin{align}
    X_t \stackrel{d}{=}  (X_t \mid N_s=n_s) \stackrel{d}{=}  (R+A_{t,s}n_s)
\end{align}
where $X_t = A_{t,s}N_s + R$. Since $N_s$ is non-degenerate, we can choose two distinct such values
$n_s, n_s' \in \mathcal N_s$ with $n_s \neq n_s'$ such that
\begin{align}
    (R+A_{t,s}n_s) \stackrel{d}{=} (R+A_{t,s}n_s') \implies R \stackrel{d}{=} R+A_{t,s}(n_s'-n_s)
\end{align}
Since no probability distribution on $\mathbb R$ is invariant under a non-zero translation, we have $A_{t,s}(n_s'-n_s)=0$. As $n_s \neq n_s'$, we conclude that $A_{t,s}=0$.
\paragraph{We conclude by showing that a zero in the mixing matrix corresponds to a pointwise cancellation of a directed path} 

We first show that the causal mechanisms are structurally minimal and we fix $i \in [p]$ and $k \in \pa_i$. We choose distinct $x_k,x'_k \in \supp(X_k)$ and we fix the remaining parent values $x_{\pa_i\setminus\{k\}}$ in their joint support. For all $n_i \in \mathcal N_i$, we have that
\begin{align}
    f_i (x_k,x_{\pa_i\setminus\{k\}},n_i) - f_i (x_k',x_{\pa_i\setminus\{k\}},n_i) = \alpha_{i,k} (x_k - x_k') \neq 0.
\end{align}
Since this holds for all $n_i \in \mathcal N_i$, we have that
\begin{align}
    \Pr \left( f_i (x_k,x_{\pa_i\setminus\{k\}},N_i) \neq f_i (x_k',x_{\pa_i\setminus\{k\}},N_i) \right)= 1.
\end{align}
Since $i \in [p]$ and $k \in \pa_i$ were arbitrary, all causal mechanisms are structurally minimal.

We now show that a zero in the mixing matrix occurs if and only if the corresponding function in Equation~\zcref{result:ind_iff_zero_mix_matix} is constant. We fix $1 \leq s < t \leq p$ and for all $n \in \mathcal N$, we have that $F(n) = An$. For all fixed $n_{-s} \in \mathcal N_{-s}$, we consider the function
\begin{align}
    n_s \mapsto F_t(n) = A_{t,s} n_s + \sum_{k\neq s} A_{t,k} n_k.
\end{align}
If $A_{t,s} = 0$, we have for all fixed $n_{-s} \in \mathcal N_{-s}$ that $n_s \mapsto F_t(n)$ is constant. Conversely, since $N_s$ is non-degenerate there exist distinct $n_s,n_s' \in \mathcal N_s$ where $n_s \neq n_s'$. If for all fixed $n_{-s} \in \mathcal N_{-s}$, we have that $n_s \mapsto F_t(n)$ is constant, we have that 
\begin{align}
    A_{t,s} (n_s - n_s') = 0.
\end{align}
Hence, $A_{t,s} =0$ because $n_s \neq n_s'$.
\end{proof}

\thmdiffmodels*
\begin{proof}[Proof of Theorem~\zcref{thm:faithfulness_jacobian_zero}]
\paragraph{We first derive the Jacobian of $F$}
We fix an arbitrary input $n=(n_i)_{i \in [p]} \in\mathcal N$. By induction, we have for all $i \in [p]$, that $F_i$ is a differentiable function of $n_1,\ldots,n_i$ only. That is for all $i \in \{1,\dots,p-1\}$, $F_i$ is constant in $n_{i+1},\dots,n_{p}$. We have for all $ 1 \leq i < k \leq p$ that 
\begin{align}
    [J_F(n)]_{i,k} = \partial_{n_k} F_i (n) =0.
\end{align}
On the diagonal of the Jacobian, we have for all $i \in [p]$ that 
\begin{align}
    [J_F(n)]_{i,i} = \partial_{n_i} F_i(n) =(\partial_{n_i} f_i)\bigl((F_k(n))_{k\in\pa_i},n_i\bigr).
\end{align}
We now consider the entry $[J_F(n)]_{2,1}=\partial_{n_1}F_2(n)$
and assume that there is a directed edge from $X_1$ to $X_2$. We have that $F_2(n)=f_2(f_1(n_1),n_2)$ and suppose that for all $n\in\mathcal N$, we have that $\partial_{n_1}F_2(n)=0$. This contradicts structural minimality of $f_2$ with respect to $X_1$.

\paragraph{Now we show that a zero in the Jacobian corresponds to a pointwise cancellation of a directed path}

We have by assumption that all causal mechanisms are structurally minimal and we fix $1 \leq s < t \leq p$. If for all fixed $n_{-s} \in \mathcal{N}_{-s}$, the function $n_s \mapsto F_t(n)$ is constant, we have for all $n \in \mathcal N$ that 
\begin{align}
    [J_F(n)]_{t,s}= \frac{\partial F_t}{\partial n_s}(n) = 0.
\end{align}
Conversely, suppose that for all $n \in \mathcal N$, we have that $[J_F(n)]_{t,s}=0$. Then, for all $n_{-s} \in \mathcal{N}_{-s}$, the function $n_s \mapsto F_t(n)$ is differentiable and has a zero derivative. By the mean value theorem, we have for all $n_{-s} \in \mathcal{N}_{-s}$ that $n_s \mapsto F_t(n)$ is constant on $\mathcal N_s$.

\paragraph{The implied conditional independence in Equation~\zcref{eq:jacobian_zero_implies_ci} follows from Theorem~\zcref{thm:pointwise_path_cond_ind}}
\end{proof}

\exampledistribcanc*
\begin{proof}[Proof of Example~\zcref{ex:distributional_cancellations}]
    For all examples, we show that the mechanisms $f_2,f_3$ are structurally minimal and that there exist indices $1\leq s<t\leq 3$ such that $X_s \indep X_t \mid X_{\pa_s}$ and for all fixed $n_{-s} \in \mathcal N_{-s}$, the function $n_s \mapsto F_t(n)$ is not constant.
    \begin{enumerate}
        \item 

        We first show structural minimality of $f_2$. We choose two distinct values $x_1,x_1' \in \mathbb R$, $x_1 \neq x_1'$, which exist since $X_1$ has a standard Gaussian distribution. We have for all $n_2 \in \mathbb R$ that
        \begin{align}
        \label{eq:sine_f_2}
            f_2(x_1,n_2) - f_2(x_1',n_2) = x_1-x_1' \neq 0.
        \end{align}
        Since Equation~\zcref{eq:sine_f_2} holds for all $n_2 \in \mathbb R$, we have that 
        \begin{align}
            \Pr \left(f_2(x_1,N_2) \neq f_2(x_1',N_2) \right) = 1.
        \end{align}
        
        For $f_3$, we additionally choose the distinct values $x_2=0$ and $x_2' = \pi$, which exist since $N_1,N_2$ are independent standard Gaussian random variables. We have for all $n_3 \in [0,2\pi]$ that
        \begin{align}
            f_3(x_1,x_2,n_3) - f_3(x_1',x_2,n_3) = x_1-x_1' \neq 0
        \end{align}
        and hence 
        \begin{align}
            \Pr \left(f_3(x_1,x_2,N_3) \neq f_3(x_1',x_2,N_3) \right) = 1.
        \end{align}
        We have for all $n_3 \in [0,2\pi]$ that
        \begin{align}
            f_3(x_1,x_2,n_3) - f_3(x_1,x_2',n_3) = \sin(n_3) - \sin(\pi + n_3) = 2 \sin(n_3)
        \end{align}
        which is zero at $n_3 \in \{0,\pi,2\pi\}$. Since $N_3$ has a uniform distribution on $[0,2\pi]$, this set has probability zero and
        \begin{align}
            \Pr \left(f_3(x_1,x_2,N_3) \neq f_3(x_1,x_2',N_3) \right) = 1.
        \end{align}
        
        Now, we show that $X_3 \indep X_2 \mid X_1$. We have for all Borel sets $A \subseteq \mathbb R$ and for almost all $x_1,x_2 \in \mathbb R$ that
        \begin{align}
        \label{eq:ind_sine_scm}
            \Pr(X_3 \in A \mid X_1 = x_1, X_2 =x_2) &= \frac{1}{2\pi}\int_{0}^{2\pi} 1_A \left[ x_1 + \sin(x_2 + u) \right] \, du \\
            &= \frac{1}{2\pi}\int_{x_2}^{2\pi+ x_2} 1_A \left[ x_1 + \sin(t) \right] \, dt \\
            &= \frac{1}{2\pi}\int_{0}^{2\pi} 1_A \left[ x_1 + \sin(t) \right] \, dt 
        \end{align}
        where the second equality holds by integration by substitution and the third equality because the integrand is $2\pi$-periodic. We have established $X_3 \indep X_2 \mid X_1$ since the final expression in Equation~\zcref{eq:ind_sine_scm} is constant in $x_2$. 

        Finally, we have for all $(n_1,n_2,n_3) \in \mathbb R^2 \times[0,2\pi]$ that 
        \begin{align}
            F(n) = \begin{pmatrix}
            n_1 \\
            n_1 + n_2 \\
            n_1 + \sin(n_1 + n_2 + n_3)
            \end{pmatrix}.
        \end{align}
        
        \item 
        We start by showing structural minimality of $f_2$. We choose $x_1=0$ and $x_1'=1$. Then, we have for all $n_2 \in \{0,1\}$ that
        \begin{align}
        \label{eq:random_path_f2}
            f_2(x_1,n_2) - f_2(x_1',n_2) = n_2 - (1-n_2) = 2n_2 -1 \neq 0.
        \end{align}
        Since Equation~\zcref{eq:random_path_f2} holds for all $n_2 \in \{0,1\}$, we have that
        \begin{align}
            \Pr \left (f_2(x_1,N_2) \neq f_2(x_1',N_2) \right) = 1.
        \end{align}

        For $f_3$, we additionally choose $x_2=0$ and $x_2'=1$. Then, we have for all $n_3 \in \{0,1\}$ that
        \begin{align}
             f_3(x_1,x_2,n_3) - f_3(x_1,x_2',n_3) = (1-n_3)x_1 - \left( (1-n_3)x_1 + n_3 \right) = -n_3.
        \end{align}
        Thus, we have that 
        \begin{align}
             \Pr \left (f_3(x_1,x_2,N_3) \neq f_3(x_1,x_2',N_3) \right) = \Pr(N_3=1)=2/3 >0.
        \end{align}
        Further, we have for all $n_3 \in \{0,1\}$ that
        \begin{align}
             f_3(x_1,x_2,n_3) - f_3(x_1',x_2,n_3) = n_3x_2 - (1-n_3 + n_3x_2) = n_3-1.
        \end{align}
        Thus, we have that 
        \begin{align}
             \Pr \left (f_3(x_1,x_2,N_3) \neq f_3(x_1',x_2,N_3) \right) = \Pr(N_3=0)=1/3 >0.
        \end{align}

        Now we show that $X_1 \indep X_3$. If $X_1=0$, then $X_2=N_2$ and $X_3=N_3N_2$ and hence
        \begin{align}
            \Pr (X_3=1\mid X_1=0) &= \Pr (N_3N_2=1\mid N_1=0) = \Pr (N_3=1, N_2=1) \\
            &= \Pr (N_3=1) \Pr(N_2=1) = \frac{2}{3} \frac{3}{4} = \frac{1}{2}.
        \end{align}
        If $X_1=1$, then $X_2=1-N_2$ and $X_3=(1-N_3) + N_3 - N_3N_2 = 1- N_3N_2$ and hence
        \begin{align}
            \Pr (X_3=1\mid X_1=1) &= \Pr (N_3N_2=0\mid N_1=1) = 1- \Pr (N_3N_2=1) \\
            &= 1- \Pr (N_3=1,N_2=1) = \frac{1}{2}.
        \end{align}
        Since $X_3 \in \{0,1\}$ and its conditional distribution is the same for both values of $X_1$, we have that $X_1 \indep X_3$.

        Finally, we have for all $(n_1,n_2,n_3) \in \{0,1\}^3$ that 
        \begin{align}
            (1-n_3)n_1 + n_3(n_1 \oplus n_2) &= n_1-n_3n_1 + n_3(n_1 +  n_2 - 2n_1n_2) \\ &= n_1 + n_3n_2 - 2n_1n_3n_2 = n_1 \oplus (n_2n_3)
        \end{align}
        where we used the fact that $n_1 \oplus n_2 = n_1 + n_2 - 2 n_1n_2$. Thus, we have for all $(n_1,n_2,n_3) \in \{0,1\}^3$ that 
        \begin{align}
            F(n) = \begin{pmatrix}
            n_1 \\
            n_1 \oplus n_2 \\
            n_1 \oplus (n_2n_3)
            \end{pmatrix}.
        \end{align}
        \end{enumerate}
\end{proof}

\section{Proofs of Section~\texorpdfstring
  {\zcref{sec:darmois}}
  {\ref{sec:darmois}}}
\label{app:proofs_darmois}
We restate the statements of Section~\zcref{sec:darmois} and prove them.

\propdarmoisminfaith*
\begin{proof}[Proof of Proposition~\zcref{prop:minimal_faithful_darmois}-\zcref{item:prop_darmois_minimal}]
    We show that the mechanisms of a Darmois triangle are structurally minimal and we start with $f_2$. By Definition~\zcref{def:darmois_triangle}, there exist $x_1,x_1' \in S$ with $x_1 \neq x_1'$ and $x_2 \in \mathbb R$ such that
\begin{align}
    a\coloneqq g(x_1,x_2) < g(x_1',x_2) \eqqcolon b.
\end{align}
For all $x_1 \in S$, we have that $g(x_1,\cdot)$ is strictly increasing and hence $g(x_1,\cdot)^{-1}$ is strictly increasing. Thus, we have for all $n_2 \in (a,b)$ that
\begin{align}
    g(x_1,\cdot)^{-1} (n_2) > x_2 \quad \text{and} \quad g(x_1',\cdot)^{-1} (n_2) < x_2.
\end{align}
We have that
\begin{align}
    \Pr \left(f_2(x_1,N_2) \neq f_2(x_1',N_2) \right) &= \Pr \left(g(x_1,\cdot)^{-1} (N_2) \neq g(x_1',\cdot)^{-1} (N_2)  \right) \\
    & \geq \Pr \left( a < N_2 < b\right)\\
    & = b - a \\
    & > 0
\end{align}
because $N_2$ follows a uniform distribution on the unit interval. For $f_3$ and since $h$ is a strictly increasing function, we have that
\begin{align}
    h(a) < h(b).
\end{align}
Hence, we have that 
\begin{align}
    \Pr \left( f_3(x_1,x_2,N_3) \neq f_3(x_1',x_2,N_3) \right) = \Pr \left( h(a) + N_3 \neq h(b) + N_3 \right) = 1.
\end{align}
We choose $x_1 \in S$ and since for all $x_1 \in S$, $g(x_1,\cdot)$ is strictly increasing, there exist $x_2, x_2' \in \supp(X_2) = \mathbb R$ with $x_2 >x_2'$ for which 
\begin{align}
    h(g(x_1,x_2)) > h(g(x_1,x_2'))
\end{align}
because $h$ is strictly increasing. Thus, we have that 
\begin{align}
    \Pr \left( f_3(x_1,x_2,N_3) \neq f_3(x_1,x_2',N_3) \right) = \Pr \left( h(g(x_1,x_2)) + N_3 \neq h(g(x_1,x_2')) + N_3 \right) = 1.
\end{align}

The proof of Proposition~\zcref{prop:minimal_faithful_darmois}-\zcref{item:prop_darmois_faithful} can be found below Proposition~\zcref{prop:minimal_faithful_darmois}.
\end{proof}

\thmdarmoisapprox*
\begin{proof}[Proof of Theorem~\zcref{thm:approximation_Darmois}]
    Fix $0<\delta<\min\{1/2,\varepsilon/2\}$ and for probability measures $\mu,\rho$, we have that 
    \begin{align}
    \label{eq:total_var_approxim}
        d_{\text{TV}} ((1-\delta)\mu+\delta \rho ,\mu) &= \sup_{A\in\mathcal B(\mathbb R)} | \mu(A) - \delta\mu(A) + \delta \rho (A) - \mu (A)| \\
        &= \delta \sup_{A\in\mathcal B(\mathbb R)} |\rho (A)- \mu(A)| \leq \delta.
    \end{align}

    \paragraph{First, we choose the noise variables and consider $X_1$}
    For the noise variables, we choose mutually independent random variables
    \begin{align}
        N_1 \sim \mu_1, \quad N_2 \sim \text{Uniform}(0,1), \quad N_3 \sim \text{Bernoulli}(\delta)
    \end{align}
    All noise variables are non-degenerate because $\mu_1$ has a continuous cumulative distribution function and $0<\delta<1$. We set 
    \begin{align}
        X_1 \coloneqq N_1
    \end{align}
    and we have that 
    \begin{align}
        \mathbb P_{X_1} = \mu_1.
    \end{align}

    \paragraph{We continue with the function $g$}
    We write $S \coloneqq \supp (X_1)$, $F_2,F_3$ for the continuous cumulative distribution functions of $\mu_2,\mu_3$ and $\Phi$ for the cumulative distribution function of a standard Gaussian distribution. We define the function $g\colon S \times \mathbb R \rightarrow (0,1) $ for all $(x,y) \in S \times \mathbb R$ by
    \begin{align}
    \label{eq:g_def_approxim}
        g(x,y)\coloneqq(1-\delta)F_2(y)+\delta\Phi(y-x),
    \end{align}
    that is, the cumulative distribution function of the mixture distribution $(1-\delta) \mu_2+ \delta \mathcal N(x,1)$ where $\mathcal N(x,1)$ is a Gaussian distribution with mean $x$ and unit standard deviation. The function $g$ is jointly continuous and for all $x \in S$, we have that $g(x,\cdot)\colon \mathbb R \rightarrow(0,1)$ is strictly increasing with limits $0$ and $1$ at $-\infty$ and $\infty$. Thus, we have for all $x \in S$ that $g(x,\cdot)$ is a strictly increasing bijection. Further, there exist $x \neq x' \in S$ and $y \in \mathbb R$ such that
    \begin{align}
        g(x,y) - g(x',y) = \delta \left(\Phi(y-x) - \Phi(y-x') \right) \neq 0
    \end{align}
    and hence, $g$ fulfils all the conditions in Definition~\zcref{def:darmois_triangle}-\zcref{item:cond_darmois_g}.

    \paragraph{We consider the random variable $X_2$}
    We choose
    \begin{align}
        X_2 \coloneqq g(X_1,\cdot)^{-1}(N_2)
    \end{align}
    and since for all $x \in S$, $g(x,\cdot)$ is strictly increasing, we have for all $y \in \mathbb R$ that 
    \begin{align}
        X_2 \leq y \iff  N_2 \leq g(X_1, y).
    \end{align}
    It follows for all $y \in \mathbb R$ that 
    \begin{align}
    \label{eq:cdf_x2_approxim}
        \Pr ( X_2 \leq y) &= 
        \mathbb E\left[ 1_{X_2 \leq y}\right]=
        \mathbb E\left[ 1_{ N_2 \leq g(X_1, y) }\right] =  
        \mathbb E\left[\mathbb E\left[ 1_{ N_2 \leq g(X_1, y)} \mid X_1 \right]\right] \\
        &= 
        \mathbb E\left[\Pr( N_2 \leq g(X_1, y) \mid X_1  )\right] 
        =
        \mathbb E\left[ g(X_1, y)\right] \\
        &=  (1-\delta)F_2(y)+\delta \mathbb E [\Phi(y-X_1)]
    \end{align}
    where the third equality holds by the law of total expectation, the fifth equality holds by the independence of $X_1$ and $N_2$ and the uniform distribution of $N_2$ and the last equality holds by the definition of $g$ in Equation~\zcref{eq:g_def_approxim}. For $Z \sim \mathcal N (0,1)$ independent of $X_1$, we have for all $y \in \mathbb R$ that 
    \begin{align}
    \label{eq:x_1_z_cdf_approxim}
        \Pr (X_1+Z \leq y) = \mathbb E \left[ \Pr (Z \leq y-X_1 \mid X_1) \right] = \mathbb E \left[ \Phi(y-X_1) \right]
    \end{align}
    which appears in the last expression in Equation~\zcref{eq:cdf_x2_approxim}. Therefore, we have by Equations~\zcref{eq:cdf_x2_approxim,eq:x_1_z_cdf_approxim} that 
    \begin{align}
        \mathbb P_{X_2} = (1-\delta) \mu_2 + \delta \mathbb P_{X_1 + Z}.
    \end{align}
    By Equation~\zcref{eq:total_var_approxim}, we have that 
    \begin{align}
         d_{\text{TV}} ( \mathbb P_{X_2} ,\mu_2) = d_{\text{TV}} \left((1-\delta) \mu_2 + \delta \mathbb P_{X_1 + Z} ,\mu_2 \right) \leq \delta < \varepsilon.
    \end{align}

    \paragraph{We finish with the function $h$ and variable $X_3$} We construct
    \begin{align}
        \nu \coloneqq (1-\delta) \mu_3 + \delta \mathcal N(0,1)
    \end{align}
    and for all $ y\in \mathbb R$, the cumulative distribution function $s\colon\mathbb R \rightarrow(0,1)$ by
    \begin{align}
        s(y) \coloneqq (1-\delta) F_3(y) + \delta \Phi (y).
    \end{align}
    The cumulative distribution function $s$ is a continuous and strictly increasing bijection. Thus, its inverse 
    \begin{align}
        h \coloneqq s^{-1}\colon (0,1) \rightarrow \mathbb R
    \end{align}
    is continuous and strictly increasing such that it fulfils the condition in Definition~\zcref{def:darmois_triangle}-\zcref{item:cond_darmois_h}. We choose 
    \begin{align}
        X_3 \coloneqq h(g(X_1,X_2)) + N_3
    \end{align}
    and by Equation~\zcref{eq:F_3_Darmois}, we have that
    \begin{align}
        X_3 = h(N_2) + N_3.
    \end{align}
    We have for all $y \in \mathbb R$ that
    \begin{align}
        \Pr(h(N_2) \leq y) = \Pr(N_2 \leq s(y)) = (1-\delta) F_3(y) + \delta \Phi (y)
    \end{align}
    such that $h(N_2) \sim \nu$. By Equation~\zcref{eq:total_var_approxim}, we have that 
    \begin{align}
    \label{eq:dist_hn2_mu3_approxim}
         d_{\text{TV}} ( \mathbb P_{h(N_2)} ,\mu_3) \leq \delta
    \end{align}
    Since $N_3$ is independent of $h(N_2)$ and equals zero with probability $1-\delta$, we have that
    \begin{align}
        \mathbb P_{X_3} = (1-\delta) \mathbb P_{h(N_2)} + \delta \mathbb P_{h(N_2) + 1}.
    \end{align}
    By Equation~\zcref{eq:total_var_approxim}, we have that 
    \begin{align}
        d_{\text{TV}} ( \mathbb P_{X_3} ,\mathbb P_{h(N_2)}) \leq \delta 
    \end{align}
    By the triangle inequality, we have that 
    \begin{align}
       d_{\text{TV}} ( \mathbb P_{X_3} ,\mu_3) \leq d_{\text{TV}} ( \mathbb P_{X_3} ,\mathbb P_{h(N_2)}) + d_{\text{TV}} ( \mathbb P_{h(N_2)},\mu_3) \leq 2\delta < \varepsilon.
    \end{align}
    We have shown that the constructed Darmois triangle matches $\mu_1$ exactly and approximates $\mu_2$ and $\mu_3$ arbitrarily well in total variation.
\end{proof}

\thmdarmoiscomplete*
\begin{proof}[Proof of Theorem~\zcref{thm:uniqueness_darmois}]
\label{proof:unique_darmois}
We reparametrise the increasing triangle following the Items~\zcref{item:cond_darmois_n2,item:cond_darmois_g,item:cond_darmois_h} of Definition~\zcref{def:darmois_triangle}.
\begin{enumerate}
    \item We define $N_2 \coloneqq F_E(E)$ and since $F_E \colon \mathbb R \rightarrow (0,1)$ is continuous and strictly increasing on $\mathbb R$, we have for all $u \in (0,1)$ that 
    \begin{align}
        \Pr(N_2 \leq u) = \Pr \left(F_E(E) \leq u \right) = \Pr \left(E \leq F_E^{-1}(u) \right) = F_E(F_E^{-1}(u)) = u
    \end{align}
    such that $N_2$ follows a uniform distribution on the unit interval and is non-degenerate. Since $F_E$ is a measurable function and by the mutual independence of $N_1,E,N_3$, we have that $N_1,N_2,N_3$ are mutually independent.
    
    \item We define the function $g\colon S \times \mathbb R \rightarrow (0,1)$ for all $x_1 \in S$ and $x_2 \in \mathbb R$ by 
    \begin{align}
        g(x_1,x_2) \coloneqq F_E \left( f(x_1,\cdot)^{-1}(x_2) \right).
    \end{align}
    We show joint continuity of $g$. Since the composition of continuous functions is continuous \citep[Theorem~4.7]{Rudin1976}, it suffices to show joint continuity of
    \begin{align}
        k(x_1,x_2)\coloneqq f(x_1,\cdot)^{-1}(x_2), \quad (x_1,x_2) \in S \times \mathbb R.
    \end{align}
    Let $\varepsilon > 0$, fix $(a,b) \in S \times \mathbb R$ and write $t \coloneqq k(a,b) \in \mathbb R$ such that $f(a,t) = f\left(a,\cdot \right) \left(k(a,b) \right) =  f(a,\cdot) \left( f(a,\cdot)^{-1}(b) \right) = b $. For all $x_1 \in S$ we have that $f(x_1,\cdot)$ is strictly increasing and therefore
    \begin{align}
    \label{eq:f_epsilon_continuity}
        f(a,t-\varepsilon) < b <f(a,t+\varepsilon).
    \end{align}
    For all $(x_1,x_2)$ sufficiently close to $(a,b)$, we have by the continuity of $f$ and Equation~\zcref{eq:f_epsilon_continuity} that
    \begin{align}
    \label{eq:f_epsilon_x_continuity}
        f(x_1,t-\varepsilon) < x_2 <f(x_1,t+\varepsilon).
    \end{align}
    and since $f(x_1,\cdot)^{-1}$ is strictly increasing, we have that
    \begin{align}
        & t-\varepsilon < k(x_1,x_2) < t + \varepsilon \\
        \iff & -\varepsilon < k(x_1,x_2) -t < \varepsilon  
    \end{align}
    and hence
    \begin{align}
         | k(x_1,x_2) -k(a,b) |< \varepsilon.
    \end{align}
    Since $(a,b)$ was arbitrary, we have shown that $k$ is continuous and hence also $g$.
    
    Next, we show for all $x_1 \in S$ that $g(x_1,\cdot)\colon \mathbb R \rightarrow (0,1)$ is a strictly increasing bijection. Since for all $x_1 \in S$ the function $f(x_1,\cdot)$ is a strictly increasing bijection, its inverse $f(x_1,\cdot)^{-1}$ has the same properties. $F_E$ is a strictly increasing bijection and the composition of two strictly increasing bijections is again strictly increasing and bijective \citep[Theorem~12.2]{Hammack2018}. 

    Now we show that the function $g$ varies with its first argument. Without loss of generality, we have that there exist $x_1,x_1' \in S$ with $x_1 \neq x_1'$ and $x_2 \in \mathbb R$ such that $f(x_1,x_2) < f(x_1',x_2)$ in the increasing triangle. We define $h\coloneqq f(x_1,x_2) \in \mathbb R$ and we have by strict monotonicity that $f(x_1',\cdot)^{-1} (h) < x_2$. Since $F_E$ is strictly increasing, we have that
    \begin{align}
        g(x_1',h) = F_E \left(f \left(x_1',\cdot \right)^{-1} (h) \right) < F_E (x_2) =  g(x_1,h).
    \end{align}

    Finally, we consider the mechanism of $X_2$. For all $x_1 \in S$, the inverse of $g(x_1,\cdot)$ is defined for all $u \in (0,1)$ by
    \begin{align}
        g(x_1,\cdot)^{-1} (u) = f\left( x_1, F_E^{-1}(u) \right).
    \end{align}
    For the mechanism of $X_2$, we thus have
    \begin{align}
    \label{eq:mechanism_x2_incr_darm}
        f(X_1,E) = f(X_1,F_E^{-1}(N_2)) = g(X_1,\cdot)^{-1}(N_2).
    \end{align}
    The function $g$ satisfies all the requirements for a Darmois triangle.
    
    \item We define for all $(x_1,u) \in S \times (0,1)$ the function 
    \begin{align}
        h_{x_1}(u) \coloneqq m \left( x_1,f(x_1,F_E^{-1} (u)) \right),
    \end{align}
    which is jointly continuous in $(x_1,u)$ since it is a composition of continuous functions \citep[Theorem~4.7]{Rudin1976}. For all $x_1 \in S$, $h_{x_1}$ is strictly increasing since it is a composition of strictly increasing functions. For all $(x_1,x_2) \in S \times \mathbb R$, we have that
    \begin{align}
    \label{eq:m_and_h_g}
        m(x_1,x_2)
        &= m\Bigl[
            x_1,\,
            f\bigl(x_1,\, f(x_1,\cdot)^{-1}(x_2)\bigr)
        \Bigr] \\
        &= m\Biggl[
            x_1,\,
            f\biggl(
                x_1,\,
                F_E^{-1}\Bigl[
                    F_E\bigl(f(x_1,\cdot)^{-1}(x_2)\bigr)
                \Bigr]
            \biggr)
        \Biggr] \\
        &= m\Biggl[
            x_1,\,
            f\biggl(
                x_1,\,
                F_E^{-1}\Bigl[
                    g(x_1,x_2)
                \Bigr]
            \biggr)
        \Biggr] \\
        &= h_{x_1} \left[  g(x_1,x_2)\right].
    \end{align}
    
    It remains to show that Equation~\zcref{eq:ind_iff_h} holds. If for all $x_1,x_1' \in S$, we have that $h_{x_1} \equiv h_{x_1'}$, then the increasing triangle has a Darmois representation for a common function $h \equiv h_{x_1}$ with 
    \begin{align}
        X_3 = h \left(g(X_1,X_2) \right) + N_3 = h(N_2) + N_3
    \end{align}
    by Equation~\zcref{eq:F_3_Darmois} and hence $X_1 \indep X_3$. Conversely, we suppose that $X_1 \indep X_3$. We have that
    \begin{align}
        X_3 = h_{X_1} (g(X_1,X_2)) + N_3 =  h_{X_1} (N_2) + N_3
    \end{align}
    by inserting the mechanism of $X_2$ from Equation~\zcref{eq:mechanism_x2_incr_darm}. We have for all $x_1 \in S$ that the distribution of $X_3$ given $X_1 = x_1$ is given by
    \begin{align}
        P_{X_3 \mid X_1 = x_1} \equiv P _{ h_{x_1}(N_2) + N_3}.
    \end{align}
    by the independence of the noise variables. The independence between $X_3$ and $X_1$ implies that there exists a set $A \subseteq S$ with $\Pr(X_1 \in A) = 1$ such that for all $x_1 \in A$, we have that 
    \begin{align}
        P_{X_3} \equiv P _{ h_{x_1}(N_2) + N_3 }
    \end{align}
    For the characteristic functions denoted by $\rho$, we have for all $(t,x_1) \in \mathbb R \times A$ that 
    \begin{align}
        \rho_{X_3} (t) = \rho _{ h_{x_1}(N_2)} (t) \rho _{ N_3} (t).
    \end{align}
    We have by Assumption~\zcref{item:increasing_character_fct} for all $t \in \mathbb R$ that $\rho _{ N_3} (t) \neq 0$, and hence, for all $(t,x_1) \in \mathbb R \times A$ that
    \begin{align}
    \label{eq:chf_n2}
        \rho _{ h_{x_1}(N_2)}(t) = \frac{ \rho_{X_3} (t)}{\rho _{ N_3} (t)}.
    \end{align}
    Since the right-hand side of Equation~\zcref{eq:chf_n2} does not depend on $x_1$, we have by the uniqueness of the characteristic functions \citep[Theorem 4.3]{Kallenberg2002} that for all $x_1,x_1' \in A$ that
    \begin{align}
    \label{eq:equality_distr_h_x}
         P _{ h_{x_1}(N_2) }  \equiv P _{ h_{x_1'}(N_2) }.
    \end{align}
    Now we show for all $x_1,x_1' \in A$ that 
    \begin{align}
    \label{eq:equiv_h_on_A}
        h_{x_1} \equiv h_{x_1'}
    \end{align}
    by contradiction. Fix $x_1,x_1' \in A$ and suppose without loss of generality that there exists a $u_0 \in (0,1)$ such that
    \begin{align}
        h_{x_1} (u_0) < h_{x_1'} (u_0).
    \end{align}
    Since $h_{x_1}$ is continuous, we can choose a $v \in (u_0,1)$ sufficiently close to $u_0$ such that
    \begin{align}
    \label{eq:ineq_contr_proof}
        h_{x_1} (v) < h_{x_1'} (u_0).
    \end{align}
    Then, we have that 
    \begin{align}
        v &= \Pr (N_2 \leq v) \\
        &= \Pr \left( h_{x_1} (N_2) \leq h_{x_1} (v) \right) \\
        &\leq \Pr \left( h_{x_1} (N_2) \leq h_{x_1'} (u_0) \right) \\
        &=\Pr \left( h_{x_1'} (N_2) \leq h_{x_1'} (u_0) \right) \\
        &=\Pr \left(N_2 \leq u_0 \right) \\
        &= u_0
    \end{align}
    where the first equality holds since $N_2$ follows a uniform distribution on the unit interval, the first inequality holds by Equation~\zcref{eq:ineq_contr_proof} and the following equality holds by Equation~\zcref{eq:equality_distr_h_x}. These steps show that $v \leq u_0$ which contradicts the choice of $v \in (u_0,1)$. 

    Now we show for all $x_1,x_1' \in S$ that $h_{x_1} \equiv h_{x_1'}$. Since $\Pr(X_1 \in A) = 1$ and $S = \supp(X_1)$, we have that $A$ is dense in $S$ \citep[Proposition~3.1.8~(3)]{Fisher}. Hence for all $x_1,x_1' \in S$, there exist sequences $(a_n)_{n\in\mathbb N}$
    and $(b_n)_{n\in\mathbb N}$ with terms in $A$ such that
    $a_n\rightarrow x_1$ and $b_n \rightarrow x_1'$. For all $x_1,x_1' \in S$, we have for all $u\in(0,1)$ by continuity that
    \begin{align}
    \label{eq:there_is_one_h}
        h_{x_1}(u) = \lim_{n\to\infty} h_{a_n}(u)  = \lim_{n\to\infty} h_{b_n}(u) = h_{x_1'}(u),
    \end{align}
    where the second equality follows from Equation~\zcref{eq:equiv_h_on_A}. We have proven Equation~\zcref{eq:ind_iff_h} and we denote the common function by $h$, that is for all $x_1 \in S$ we have that $h \equiv h_{x_1}$. 

    For the mechanism of $X_3$, we have by Equation~\zcref{eq:m_and_h_g} and \zcref{eq:there_is_one_h} that
    \begin{align}
         m(X_1,X_2) + N_3 = h(g(X_1,X_2)) + N_3
    \end{align}
    which concludes the proof that the increasing triangle has a Darmois representation.
\end{enumerate}
\end{proof}

\newpage
\bibliographystyle{unsrtnat}
\bibliography{references}

\end{document}